\pdfoutput=1
\documentclass[10pt,twocolumn,letterpaper]{article}

\usepackage[pagenumbers]{cvpr}

\usepackage{float}
\usepackage{colortbl}
\usepackage{multirow}
\floatstyle{ruled}
\newfloat{algorithm}{t}{loa}
\floatname{algorithm}{Algorithm}

\makeatletter
\renewcommand{\paragraph}{\@startsection{paragraph}{4}{\z@}%
  {\z@}{-1em}{\normalfont\normalsize\bfseries}}
\makeatother

\definecolor{cvprblue}{rgb}{0.21,0.49,0.74}
\usepackage[breaklinks,colorlinks,allcolors=cvprblue]{hyperref}
\hypersetup{
  pdftitle={From Pixels to Features: Rethinking Visual Compression for Multimodal Embeddings},
  pdfauthor={Hongli Wen, Zhinan Xie, Xing Lan, Qinghao Hu, Jian Cheng, Peisong Wang}
}

\def\confName{CVPR}
\def\confYear{2027}

\newcommand\blfootnote[1]{%
  \begingroup
  \renewcommand\thefootnote{}\footnote{#1}%
  \addtocounter{footnote}{-1}%
  \endgroup
}

\title{From Pixels to Features: Rethinking Visual Compression for Multimodal Embeddings}

\author{%
  Hongli Wen$^{1,2}$ \quad
  Zhinan Xie$^{1,2}$ \quad
  Xing Lan$^{3}$ \quad
  Qinghao Hu$^{1,2}$ \quad
  Jian Cheng$^{1,2}$ \quad
  Peisong Wang$^{1,2,*}$\\[4pt]
  \normalsize $^{1}$Institute of Automation, Chinese Academy of Sciences, Beijing, China\\
  \normalsize $^{2}$University of Chinese Academy of Sciences, Beijing, China \quad
  $^{3}$Northeastern University, Shenyang, China
}

\begin{document}
\maketitle
\blfootnote{\raggedright $^{*}$Corresponding author: \href{mailto:peisong.wang@nlpr.ia.ac.cn}{\texttt{peisong.wang@nlpr.ia.ac.cn}}.}

\begin{abstract}
  Multimodal embedding models encode images, text, and documents into a shared space, but long visual sequences impose substantial encoding costs.
  Pruning methods that require attention maps, class tokens, or a paired retrieval query restrict compression to particular architectures or input configurations.
  We analyze visual redundancy across pixel and feature spaces and show that local token structure and cross-layer information transfer shape embedding stability.
  These findings motivate {\upshape\textsc{DuaCE}}, a training-free method that combines adaptive image resolution with local feature summaries and complementary token selection under one final visual-token budget.
  The pixel stage adjusts resolution to image detail before contextual encoding, so redundancy is reduced before visual information mixes across regions.
  The feature stage weights regional features along their leading local direction and retains complementary original tokens to preserve details that aggregation can obscure.
  Both stages operate on the current input and frozen features, without attention maps, class-token scores, or access to the opposite retrieval input.
  Experiments on MMEBv2 subsets demonstrate a better balance between token reduction and embedding accuracy across visual retrieval, localization, question answering, and document tasks.
\end{abstract}

\suppressfloats[t]
\begin{figure}[t]
  \centering
  \captionsetup[subfigure]{font=scriptsize,skip=1pt}
  \begin{subfigure}{\columnwidth}
    \centering
    \includegraphics[width=\linewidth]{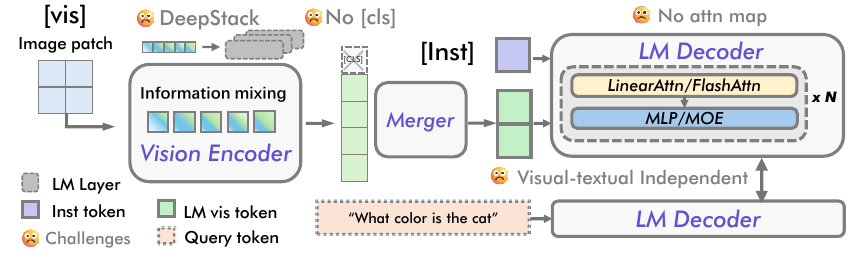}
    \caption{Architectural and input shifts hinder transfer.}
    \label{fig:motivates}
  \end{subfigure}
  \par\vspace{3pt}
  \begin{subfigure}{\columnwidth}
    \centering
    \includegraphics[width=.94\linewidth]{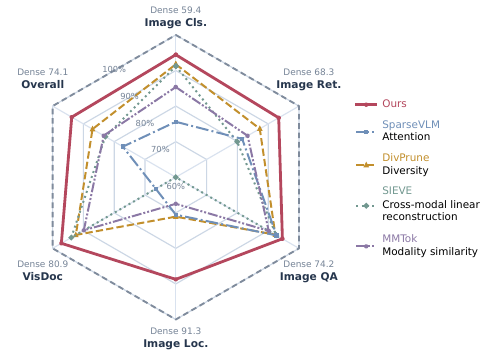}
    \caption{Performance of {\upshape\textsc{DuaCE}} at 10\% token retention.}
    \label{fig:main-results-radar}
  \end{subfigure}
  \caption{\textbf{Visual compression must accommodate architecture and task diversity.}
    (a) Embedding backbones vary in visual mixing, DeepStack connections, and decoder design; class tokens and attention maps are not universal interfaces.
    (b) Five category scores and the 24-task Overall from \cref{tab:main-results}.
  }
  \label{fig:teaser}
\end{figure}

\section{Introduction}
\label{sec:intro}

Embedding models map heterogeneous information into a unified semantic space for retrieval.
Recent advances~\cite{jiang2025vlm2vec,meng2025vlm2vecv2,li2026qwen3vlembedding,zhou2026wemm} have extended their capabilities
from text-only retrieval to diverse multimodal tasks, including image-text matching, document understanding, and video retrieval.
These models also serve as key components in retrieval-augmented generation, long-term agent memory~\cite{yu2025visrag,long2025m3agent},
and System~1 decision frameworks~\cite{cheng2026metaencoder,kwok2026clm}.

However, multimodal embedding models remain burdened by the redundant visual tokens inherited from vision-language models (VLMs),
which dominate both computational overhead and GPU memory consumption across the sequence.
Although this visual token bottleneck has been extensively studied in autoregressive VLMs, a critical question remains:
\emph{can these solutions be trivially transferred to multimodal embedding models?}

\textbf{Intrinsic architectural differences prevent effective transfer.}
In the papers on VLMs, considerable effort has been devoted to importance-based visual token reduction.
These methods typically rely on model-specific indicators, such as the [CLS] token from the
visual encoder \cite{v2drop,visionzip,score,prumerge,vispruner,visiondrop} or
early-layer attention weights in the language model (LM) \cite{fastv,sparsevlm,d2pruner}.
However, the former is incompatible with backbones lacking a class token
(e.g., SigLIP-2), while the latter poses severe
deployment incompatibilities for architectures leveraging linear mixers or optimized attention kernels~\cite{dao2024flashattention2}.

The distinct task formulations and model designs of multimodal embedding models
pose unique challenges for token compression.
Specifically, queries and candidates are often encoded independently
into separate representations~\cite{meng2025vlm2vecv2}.
This lack of cross-modal co-occurrence deprives visual tokens of
textual context, rendering text-guided pruning schemes largely ineffective.
Furthermore, modern embedding backbones increasingly depart from
the standard LLaVA~\cite{liu2024llava15} paradigm
by integrating linear attention and multi-level feature injection
such as DeepStack~\cite{meng2024deepstack,bai2025qwen3vl},
creating additional structural barriers for existing methods.

\textbf{Spatially unaware token selection leads to geometric and algebraic information loss.}
Another stream of work~\cite{divprune,cdpruner,dart,vprune} prioritizes diversity,
positing that high-coverage subsets preserve representation fidelity via heuristic metrics like
pairwise cosine similarity~\cite{spare}. However, treating visual tokens as isolated instances neglects
both the intrinsic spatial locality of visual sequences and the global geometry of the representation manifold.
This limitation is particularly detrimental when handling visual tokens that intricately entangle multi-level
semantics~\cite{deria2026come,karki2026reading,svdprune,spare}.

To bypass these bottlenecks without relying on architecture-specific tokens, attention maps, or textual guidance,
we investigate visual token behavior across layers and the information propagation dynamics underlying multimodal embedding generation.
We find that visual redundancy exists in both the raw pixel domain and the latent space, varying dynamically across tasks.
Because spatial redundancies are hard to disentangle once mixed in the encoder,
mitigating them effectively requires space-specific strategies aligned with each domain's geometry.

Specifically, within the latent space, visual tokens retain intra-layer sequence locality
but shed their original pixel-level spatial correspondence, necessitating holistic modeling within a vector subspace
rather than isolated token selection. Across layers, visual semantics progressively diffuse and aggregate into the embedding token,
obscuring per-token importance in deeper layers and corroborating the efficacy of late-layer random pruning~\cite{worsethanrandom}.
Finally, we show that the asymmetric nature of multimodal embedding tasks naturally guides asymmetric budget allocation.

Based on these findings, we introduce \textsc{DuaCE} (\textbf{Dua}l-space \textbf{C}ompression for \textbf{E}mbeddings), a unified visual token reduction framework that bridges the pixel and latent spaces
without relying on special tokens, cross-modal attention, or explicit textual guidance.
Instead, it leverages spatial organization and collective subspace information to retain complementary visual evidence under the target budget (\cref{fig:teaser}).
Specifically, in the pixel space, we apply offline-calibrated resizing tailored to each task and encoding side,
cheaply filtering low-level redundancy before vision encoding.
In the feature space, we treat visual tokens as a correlated feature matrix rather than independent points.
Combining visual semantics with spatial coordinates and local detail residuals,
we construct a partition-conditioned similarity metric and keep informative tokens via a regularized D-optimal objective.
To preserve both global context and fine details, unselected tokens within each spatial partition
are adaptively aggregated into regional summaries weighted by dominant principal directions in a low-dimensional subspace,
coexisting alongside the selected detail tokens.
Finally, exploiting the modality asymmetry of embedding tasks, we allocate asymmetric compression budgets
across the query and corpus sides, and assign tighter budgets to text-accompanied inputs
while preserving higher visual capacity for image-dominant ones, without exposing the token selector to text inputs.
Our main contributions are summarized as follows:

\begin{itemize}
  \item \textbf{Problem Analysis and Design Principles.}
    We identify bottlenecks of transferring autoregressive VLM pruning to multimodal embedding models,
    revealing key visual token dynamics that inform principled,
    architecture-agnostic compression design.

  \item \textbf{Training-Free, Deployment-Friendly Framework.}
    We introduce a training-free token reduction framework without textual guidance or attention maps.
    It couples pixel-space pooling with subspace-preserving token selection
    and principal-weighted local summarization,
    guided by asymmetric content-aware budget allocation.

  \item \textbf{Empirical Validation and Efficiency.}
    Experiments on embedding benchmarks show that \textsc{DuaCE} accelerates encoding and
    consistently preserves accuracy on MMEBv2 subtasks with no retraining or kernel incompatibilities.
\end{itemize}

\section{Related Work}
\label{sec:related-works}

\paragraph{Multimodal embeddings and their applications.}
Modern multimodal embedding models map heterogeneous inputs into a shared space for retrieval.
Building on vision-language backbones, VLM2Vec and GME support instruction-conditioned multimodal retrieval \cite{jiang2025vlm2vec,zhang2025gme}.
Subsequent models~\cite{meng2025vlm2vecv2,li2026qwen3vlembedding} further extend these capabilities to visual documents and videos.
WeMM-Embedding combines multimodal alignment with fine-grained relevance training to support images, videos, and visual documents~\cite{zhou2026wemm}.
These representations support document RAG, as in VisRAG \cite{yu2025visrag},
long-term visual memory retrieval, as in M$^3$-Agent \cite{long2025m3agent},
and System~1 decisions, as explored by MetaEncoder \cite{cheng2026metaencoder}.

\paragraph{Visual token pruning for VLMs.}
To mitigate redundancy in long visual sequences, importance-based methods rely on either vision-encoder signals or LLM attention scores.
Before LLM processing, VisionZip retains informative and complementary features from the vision encoder~\cite{visionzip}; within the LLM, FastV removes low-attention tokens after early layers~\cite{fastv}, while SparseVLM incorporates text-guided scoring and feature recycling~\cite{sparsevlm}.
In contrast, diversity-based methods minimize inter-token redundancy by maximizing subset diversity (DivPrune~\cite{divprune}), jointly considering diversity and instruction relevance (CDPruner~\cite{cdpruner}), or removing duplicated features beyond importance scores (DART~\cite{dart}).

\section{Motivation}
\label{sec:motivation}
\newcommand{\motivationPixelFigure}{%
  \begin{figure}[!htbp]
    \centering
    \includegraphics[width=\linewidth]{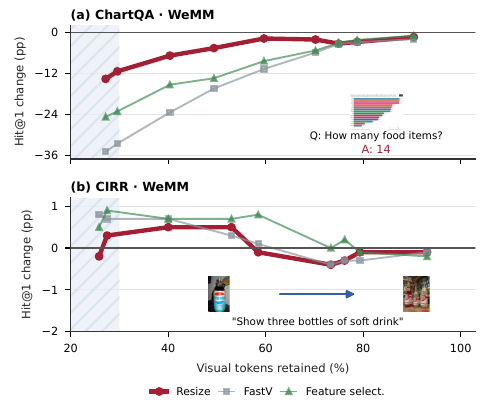}
    \caption{\textbf{Identical Proportions, Distinct Spaces, and Varying Operators.}
      WeMM query-side compression on (a) ChartQA and (b) CIRR.
      Axes give measured visual-token retention and Hit@1 change.
    Feature selection uses a DivPrune-style metric.}
    \label{fig:motivation:pixel}
  \end{figure}%
}

\newcommand{\motivationResponseFigure}{%
  \begin{figure}[!htbp]
    \centering
    \includegraphics[width=\linewidth]{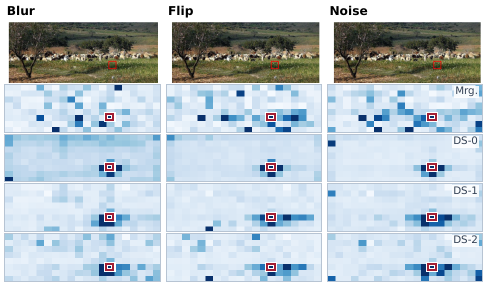}
    \caption{\textbf{Pixel interventions produce distributed activation.}
      One A-OKVQA example: blur, flip, and noise inputs and L2 responses at the Qwen3 merger (Mrg.) and DeepStack (DS) outputs.
    }
    \label{fig:motivation:pixel_response}
  \end{figure}%
}

\newcommand{\motivationOrderFigure}{%
  \begin{figure}[!htbp]
    \centering
    \includegraphics[width=\linewidth]{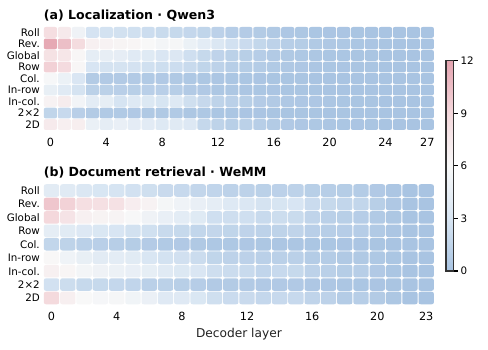}
    \caption{\textbf{Shuffle visual tokens and observe changes.}
      Colors show mean cosine loss between output embeddings, $100(1-\cos)$, over eight inputs on a 0--12 scale.
      Rev.\ denotes reversal, In-row/In-col.\ denote shuffling within rows/columns, and $2\times2$ denotes shuffling within local blocks.
    }
    \label{fig:motivation:order}
  \end{figure}%
}

\newcommand{\motivationStructureFigure}{%
  \begin{figure}[!htbp]
    \centering
    \includegraphics[width=\linewidth]{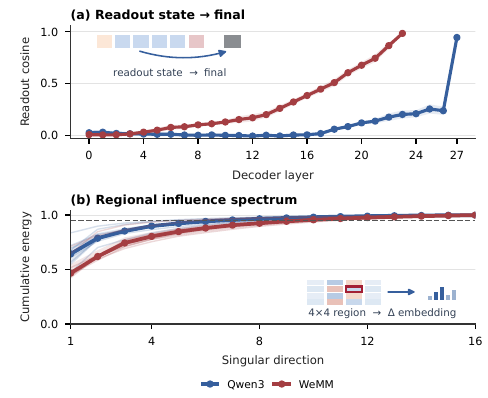}
    \caption{\textbf{Properties of readout vectors across layers.}
      At each layer, we refer to the state at the result token position as the readout token.
      (a) Readout-to-final cosine at different layers;
      (b) cumulative singular energy of the 16-row embedding-change matrix from $4\times4$ regional zeroing.
    Qwen3 and WeMM median direction counts for 95\% energy are 7 and 10.}
    \label{fig:motivation:structure}
  \end{figure}%
}

\newcommand{\motivationFlowFigure}{%
  \begin{figure}[!htbp]
    \centering
    \includegraphics[width=\linewidth]{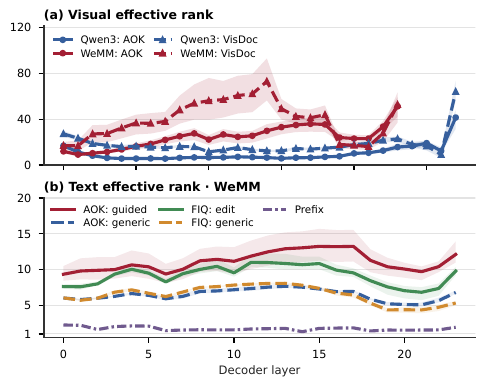}
    \caption{\textbf{Different rank trajectories of visual and text tokens.}
      (a) Uncentered visual effective rank for Qwen3 and WeMM on QA and document tasks.
      (b) Ranks of pooled text tokens across tasks.
    }
    \label{fig:motivation:flow}
  \end{figure}%
}

Effective visual compression must adapt to diverse embedding architectures while retaining retrieval-critical semantics,
as illustrated in \Cref{fig:motivates}. We systematically analyze
how pixel granularity, spatial locality, latent-space geometry, and text guidance govern the output.

\subsection{Pixel and Feature Redundancy Differ}
\label{sec:motivation:pixel}

We first examine redundancy prior to visual encoding. As shown in \cref{fig:motivation:pixel},
at matched low token budgets, directly resizing query images outperforms attention- and diversity-based pruning
on ChartQA and stays competitive on CIRR. It demonstrates that simple resolution scaling can effectively remove pixel-space redundancy.
Since the retention-accuracy curves show that the trade-off between resizing and feature selection varies with task and budget,
resolution allocation should reflect task-specific detail demands and coordinate with downstream feature pruning.
\motivationPixelFigure

Transitioning from pixels to features, however, breaks one-to-one spatial correspondence due to contextual mixing across image patches.
Applying perturbations in \cref{fig:motivation:pixel_response} reveals that activation changes in layers of Qwen3
peak locally yet propagate to distant positions. Encoded vision tokens thus represent globally entangled semantics rather than
isolated source patches. While pixel reduction regulates pre-encoding detail,
feature compression must preserve the abstract structure of this mixed latent space.
This distinction is overlooked by recent methods whose spatial visualizations equate irrelevant pixels with redundant feature tokens.
\motivationResponseFigure

\subsection{Local Structure Survives Feature Mixing}
\label{sec:motivation:local}

While visual encoding mixes semantic content across patches, do feature sequence positions still retain pixel-like spatial locality?
To investigate this, we apply local versus global permutations to visual tokens at the first decoder block
across RefCOCO, ImageNet-1K, and VisRAG-ArxivQA. As illustrated in \cref{fig:motivation:order},
local neighborhood shuffling, particularly within $2\times2$ windows, perturbs the final embedding substantially less than
global random shuffling across both models and layers.
This confirms that token sequences retain strong spatial locality despite global semantic mixing of pixels.
Feature compression should therefore respect local neighborhood structure rather than treating tokens as unordered sets.
\motivationOrderFigure

Spatial arrangement affects the final embedding even when the visual vectors themselves remain unchanged.
Because permutations preserve every visual vector and all pairwise distances,
the resulting embedding shifts cannot be attributed to variations in feature diversity alone.
Rather, the milder impact of neighborhood shuffling reveals that
the model tolerates local rearrangements while remaining sensitive to large-scale spatial discontinuities.
This directly motivates neighborhood-aware summarization that preserves regional context
even when individual visual tokens are pruned or merged.

\subsection{The Vector Space of Visual Tokens}
\label{sec:motivation:directions}

However, purely regional summarization overlooks the algebraic structure of the vector space spanned by visual tokens,
which we term the \emph{visual feature space}.
While mean pooling discards intra-region token variations,
selecting tokens as isolated points based solely on magnitude or direction ignores their joint linear dependencies.
To characterize this global structure, we examine the uncentered visual feature spectra via \emph{effective rank},
defined as the exponential of the Shannon entropy of normalized squared singular values.
As shown in \cref{fig:motivation:flow}a,
the effective rank of visual features on A-OKVQA and ArxivQA is substantially lower than the
token count in early decoder layers,
indicating that feature energy concentrates in a few dominant directions with considerable directional redundancy.
With increasing decoder depth, effective rank rises despite a fixed token count, while mean pairwise cosine similarity drops.
Notably, VisDoc features consistently exhibit a higher effective rank than A-OKVQA features across layers in both models.
This progression confirms that decoder layers progressively mix semantics across tokens, dispersing feature energy into more directions.
Consistent with Wang et al.~\cite{worsethanrandom}, who show that deep-layer token contributions become uniform and
existing pruning methods perform worse than random selection,
compression should exploit shallow-layer energy concentration and directional separability prior to deep contextual mixing.
Moreover, as isolated pairwise cosine scores are inherently layer-dependent and fail to capture joint subspace geometry,
compression should be designed around the holistic structure of the visual feature space.

Viewing the visual space as a whole, we next analyze how perturbing independent spatial regions shifts the final embedding.
We partition the feature grid into $4\times4$ regions, zero out each region $g$ in turn,
and stack the resulting embedding shifts into a response matrix $D_{g,:}=(\mathbf{e}_{-g}-\mathbf{e})^\top$,
where $\mathbf{e}$ and $\mathbf{e}_{-g}$ denote the original and perturbed embeddings, respectively.
As shown in \cref{fig:motivation:structure}b, the median number of singular directions required to explain 95\% of the response
energy is much smaller than 16, the number of spatial regions.
Thus, even broad spatial perturbations induce embedding variations concentrated along a compact set of shared directions,
demonstrating that the visual space encodes visual information within a low-dimensional directional subspace.
Consequently, effective compression requires pairing \emph{local summarization} to preserve regional context
with \emph{direction preservation} to retain complementary variations.
\motivationStructureFigure

\subsection{Information Flow and Guidance}
\label{sec:motivation:flow}

To complete the final stage of the journey from pixels to embeddings,
we trace how visual information flows through the feature space into the output vector.
\Cref{fig:motivation:structure}a illustrates how the output embedding progressively aggregates information from visual and text tokens
across layers and converges toward its final direction.
Because causal attention prevents visual tokens from attending to subsequent guidance text,
they interact solely within the visual sequence and rely on suffix tokens to read out their information.
For each token group, we compute the uncentered spectral entropy $H=-\sum_j p_j\log p_j=\log r_{\mathrm{eff}}$,
where $p_j$ denotes the normalized squared singular-value energy and $r_{\mathrm{eff}}$ is the effective rank.
As shown in \cref{fig:motivation:flow}b, the effective rank of the suffix text exhibits substantially larger variations
under task-specific guidance than under generic prompts.
Moreover, guided trajectories maintain consistently higher effective rank on both A-OKVQA and FashionIQ,
indicating that richer visual information is absorbed into the guided suffix.
Since the suffix comprises only prompt tokens and the final readout position,
task guidance acts as an intermediate relay that buffers visual semantics for the final output vector.

\motivationFlowFigure

To verify this relay mechanism, we compare question-guided and generic prompts on the same A-OKVQA images by
either zeroing visual-token states or bypassing layer-wise visual updates and
measuring the cosine similarity to the unperturbed embedding.
As shown in \cref{tab:motivation:guidance}, late-layer visual erasure consistently yields higher similarity
under question guidance across every paired image in both models,
confirming that task guidance buffers against late-layer visual loss.
Bypassing visual updates also perturbs the embedding less than full erasure;
with the readout trajectory, this shows late layers read out existing visual states without continued interactions.
Compression budgets should therefore adapt to the appearance of guidance
while preserving readout-critical visual semantics.

\paragraph{Implications for compression.}
Compression should  preserve pixel granularity, spatial locality, and spectral coverage.
Input resolution controls pre-encoding detail, local summarization retains regional context,
and directional selection ensures that complementary feature variations survive reduction.
Moreover, token budgets should scale with decoder depth and textual guidance, as both govern the outputs' reliance on visual token states.
\par\addvspace{4pt}\noindent
\begin{minipage}{\columnwidth}
  \captionsetup{type=table}
  \centering
  \caption{\textbf{Visual token perturbations in layers.}
    Mean cosine to each prompt's original outputs over eight A-OKVQA images.
    Erase zeros tokens while Skip update restores residual flow.
  }
  \label{tab:motivation:guidance}
  \footnotesize
  \setlength{\tabcolsep}{3pt}
  \renewcommand{\arraystretch}{1.08}
  \newcommand{\guidancehead}[1]{{\fontsize{7.5}{8.5}\selectfont #1}}
  \begin{tabular*}{\columnwidth}{@{\extracolsep{\fill}}lcccc@{}}
    \toprule[.6pt]
    \multirow{2}{*}[-.7pt]{\guidancehead{\textbf{Prompt}}}
    & \guidancehead{\textbf{Qwen3} {\color{black!60}L21}}
    & \guidancehead{\textbf{WeMM} {\color{black!60}L18}}
    & \multicolumn{2}{c@{}}{\guidancehead{\textbf{Qwen3} {\color{black!60}L7}}} \\[-1pt]
    \cmidrule(lr){2-2}\cmidrule(lr){3-3}\cmidrule(l){4-5}
    & \guidancehead{Erase} & \guidancehead{Erase} & \guidancehead{Erase} & \guidancehead{Skip update} \\[-1pt]
    \midrule[.3pt]
    Generic & 0.3233 & 0.7587 & 0.1247 & 0.9886 \\
    \textbf{Guided} & \textbf{0.8589} & \textbf{0.8990} & \textbf{0.4016} & \textbf{0.9900} \\
    \bottomrule[.6pt]
  \end{tabular*}
\end{minipage}\par

\section{Method}
\label{sec:method}

\begin{figure*}[t]
  \centering
  \includegraphics[width=\textwidth]{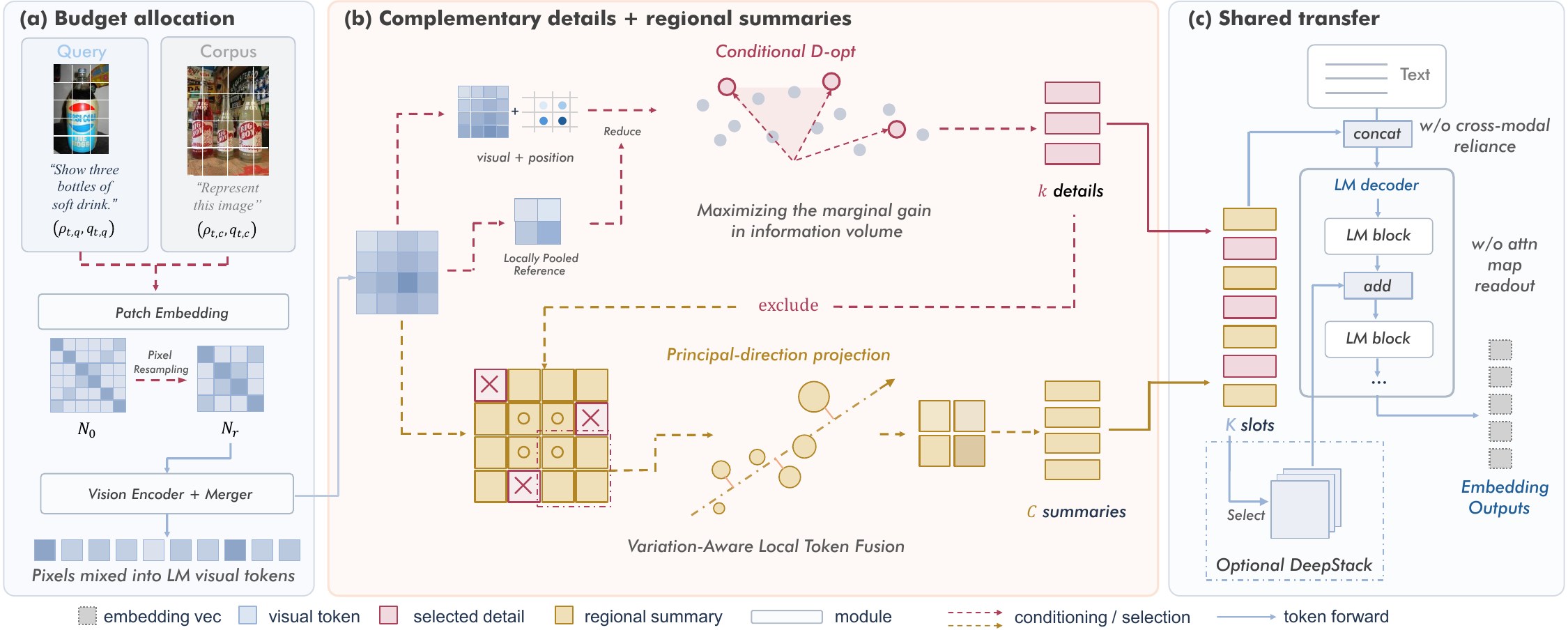}
  \caption{\textbf{Overview of \textsc{DuaCE}.}
    (a) Asymmetric budgets control image resizing.
    (b) Conditional D-optimal selection retains complementary details, and local fusion summarizes the remaining tokens.
    (c) The compressed tokens enters the LM with aligned positions.
  }
  \label{fig:method:overview}
\end{figure*}

\textsc{DuaCE} compresses pixels and features at the inputs to the vision encoder and the LM, respectively, as illustrated in \cref{fig:method:overview}.
Token budgets are partitioned across the encoding sides,
and then allocated within each sample between pixel resolution and remaining feature-space selection.
Within this budget, a spatial conditional D-optimal selector preserves complementary details,
followed by local fusion to summarize context.

\subsection{Pixel Redundancy Removal}
\label{sec:method:resize}

For task $t$ and encoding side $s\in\{\mathrm{query},\mathrm{corpus}\}$,
we store an offline-calibrated pair $(\rho_{t,s},q_{t,s})$ for each operating budget.
As analyzed in \cref{sec:motivation:flow}, text-accompanied inputs admit tighter visual budgets than image-dominant inputs.
Here $\rho_{t,s}$ defines the asymmetric target visual retention and $q_{t,s}$ controls the candidate resolution.
A small set of images is used to calibrate $q_{t,s}$
such that the output cosine similarity falls below the threshold.
We define the final count before resizing and omit the task and side subscripts below.
Let $h_0\times w_0$ denote the dimensions of the visual-token grid and $N_0=h_0w_0$ its token count.
The retention target $K=K_\rho$ is
\begin{equation}
  h_\rho=\lfloor h_0\sqrt\rho+\tfrac12\rfloor,\;
  w_\rho=\lfloor w_0\sqrt\rho+\tfrac12\rfloor,\;
  K_\rho=h_\rho w_\rho.
  \label{eq:method:budget}
\end{equation}
Each axis is clamped to its valid native range.
The resize rate $q\geq\rho$ determines a candidate grid of $N_q=h_qw_q$ tokens, with $h_q$ and $w_q$ computed analogously.
Antialiased bicubic downsampling precedes the vision encoder, which produces the visual-token sequence for the LM,
$X\in\mathbb{R}^{N_q\times D}$.
The final feature stage prunes tokens from $N_q$ to $K$, yielding an overall ratio of $K/N_0$.

\subsection{Region-Conditioned Detail Token Selection}
\label{sec:method:selection}

Regional summaries and individual detail tokens compete for the same token budget.
A coarse rectangular grid reserves $C$ regional summaries, and $k=K-C$ original tokens are retained as details.
The grid follows the image aspect ratio, so its product $C=h_cw_c$ approximates a prescribed fraction $\beta K$.
Each cell $\mathcal C_g$ protects its native center as a summary anchor.
The eligible set $\mathcal U$ contains all non-anchor tokens, so each cell retains at least its anchor for summarization after selection.

We construct token representations from visual features $X$, spatial encodings, and local variance.
We write $\widehat x_i=\operatorname{nrm}(x_i)$, where $\operatorname{nrm}(v)=v/\max(\|v\|_2,\varepsilon)$ and $\varepsilon>0$.
The spatial encoding $p_i$ concatenates sine and cosine features of the normalized row and column coordinates
at the first two frequencies,
followed by unit normalization.
We partition the grid into fixed reference cells $\{\mathcal R_b\}$ of size $n_b=|\mathcal R_b|$ and compute their means $\mu_b=n_b^{-1}\sum_{i\in\mathcal R_b}x_i$.
This partition is independent of the summary count.
For token $i$ in reference cell $b(i)$, the weighted representation is
\begin{equation}
  \begin{aligned}
    \phi_i&=[\sqrt{1-\alpha}\,\widehat x_i;\sqrt\alpha\,p_i],\quad
    z_i=\sqrt{w_i}\,\operatorname{nrm}(\phi_i),\\
    r_i&=\frac{\|x_i-\mu_{b(i)}\|_2^2}{\max(\|x_i\|_2^2,\varepsilon)},\quad
    w_i=\sqrt{\mathcal B(r)_i}.
  \end{aligned}
  \label{eq:method:geometry}
\end{equation}
Here $\alpha\in(0,1)$ controls the contribution of the spatial encoding, and
$\mathcal B(v)_i=b_0+(1-b_0)(v_i-v_{\min})/\max(v_{\max}-v_{\min},\varepsilon)$
maps the within-image residual scores to a bounded positive range, with $0<b_0<1$.
Tokens with larger deviations from their local mean receive higher weights in the selection kernel.

The conditional kernel reduces redundancy between candidate tokens and regional representations.
For $B$ reference cells, let $A=[a_1,\ldots,a_B]^\top$ contain their normalized mean joint features.
We compute the regional references and conditional kernel as
\begin{equation}
  \begin{aligned}
    a_b&=\operatorname{nrm}\!\left(n_b^{-1}\!\sum_{i\in\mathcal R_b}\phi_i\right),\quad
    \kappa_b=\left\|n_b^{-1}\!\sum_{i\in\mathcal R_b}\widehat x_i\right\|_2^2,\\
    G&=ZZ^\top-ZA^\top(AA^\top+\Gamma)^{-1}AZ^\top,
  \end{aligned}
  \label{eq:method:kernel}
\end{equation}
Here $\Gamma=\operatorname{diag}(\eta_0+\eta_1(1-\kappa_b))$ with $\eta_0,\eta_1>0$, and $Z$ stacks $z_i$ for $i\in\mathcal U$.
The score $\kappa_b$ measures feature consistency within each reference cell.
Cells with similar features apply stronger redundancy suppression, while cells with more varied features retain a larger contribution to $G$.
The positive diagonal regularizer $\Gamma$ yields a positive semidefinite kernel.
We formulate selection as regularized D-optimal design and select $k$ tokens by maximizing the log-determinant:
\begin{equation}
  \max_{\mathcal S\subseteq\mathcal U,\,|\mathcal S|=k}
  f(\mathcal S)=\log\det\!\left(I+G_{\mathcal S,\mathcal S}/\lambda\right),
  \label{eq:method:selection}
\end{equation}
The parameter $\lambda>0$ controls the regularization strength.
Since the logarithm is strictly increasing, this is equivalent to maximizing $\det(I+G_{\mathcal S,\mathcal S}/\lambda)$.
As the log-determinant quantifies the information volume of the spanned subspace,
candidates redundant with existing selections produce negligible volume gain,
steering successive steps toward linearly independent, complementary directions.

We optimize Eq.~\eqref{eq:method:selection} with greedy selection and incremental Cholesky updates.
Candidate scores $d_i$ are initialized from the diagonal of $G+\lambda I$ and updated after each selected token.
At each step, we choose the candidate with the largest score, whose objective gain is $\log(d_i/\lambda)$, and compute its kernel column for the update.
The selected tokens retain their original positions,
while the remaining tokens form groups $\mathcal G_g=\mathcal C_g\setminus\mathcal S$ for fusion in the next stage.

\newcommand{\dn}[2]{#1\,{\fontsize{3.6}{4.1}\selectfont\textcolor{black!65}{\ensuremath{\scriptstyle\downarrow}\,#2}}}
\newcommand{\up}[2]{#1\,{\fontsize{3.6}{4.1}\selectfont\textcolor{ForestGreen}{\ensuremath{\scriptstyle\uparrow}\,#2}}}
\newcommand{\eq}[1]{#1\,{\fontsize{3.6}{4.1}\selectfont\textcolor{gray}{\ensuremath{\scriptstyle\leftrightarrow}}}}
\newcommand{\bdn}[2]{\textbf{#1}\,{\fontsize{3.6}{4.1}\selectfont\textcolor{black!65}{\ensuremath{\scriptstyle\downarrow}\,#2}}}
\newcommand{\bup}[2]{\textbf{#1}\,{\fontsize{3.6}{4.1}\selectfont\textcolor{ForestGreen}{\ensuremath{\scriptstyle\uparrow}\,#2}}}
\newcommand{\udn}[2]{\underline{#1}\,{\fontsize{3.6}{4.1}\selectfont\textcolor{black!65}{\ensuremath{\scriptstyle\downarrow}\,#2}}}
\newcommand{\uup}[2]{\underline{#1}\,{\fontsize{3.6}{4.1}\selectfont\textcolor{ForestGreen}{\ensuremath{\scriptstyle\uparrow}\,#2}}}
\newcommand{\methodhead}[2][0.54in]{\makebox[#1][c]{\strut #2}}
\newcommand{\prunelayer}[1]{\textsuperscript{\fontsize{4.5}{5}\selectfont #1}}
\newcommand{\ourscell}[1]{#1}
\newcommand{\ourshead}[1]{\makebox[0.54in][c]{\strut #1}}
\newsavebox{\ratebartext}
\newcommand{\ratebar}[2]{\cellcolor{#1}\sbox{\ratebartext}{\textbf{#2}}\raisebox{0pt}[\dimexpr\ht\ratebartext+2pt\relax][\dimexpr\dp\ratebartext+2pt\relax]{\usebox{\ratebartext}}}

\begin{table*}[t]
  \centering
  \scriptsize
  \setlength{\tabcolsep}{0pt}
  \setlength{\minrowclearance}{0pt}
  \caption{\textbf{Performance comparison of pruning methods on Qwen3-VL-Embedding 2B.}
    Bold and underlined values mark the best and second-best results among compressed methods; small arrows show the change from Dense.
    DuaCE-N, DuaCE-R, and DuaCE-A use native resolution, 25\% resizing, and adaptive resizing.
    Superscripts mark pruning before zero-indexed LM layers (0: after the merger; 3,7,16: progressive stages); V denotes resizing before the vision encoder.
  Full implementation details are deferred to the supplementary material.}
  \label{tab:main-results}
  \resizebox{\textwidth}{!}{%
    \begin{tabular}{@{}p{0.68in}p{0.45in}|c|*{9}{c}|>{\columncolor{blue!3}\centering\arraybackslash}p{0.54in}>{\columncolor{blue!3}\centering\arraybackslash}p{0.54in}>{\columncolor{blue!3}\centering\arraybackslash}p{0.54in}@{}}
      \toprule
      Task & Metric
      & \methodhead{Dense} & \methodhead{MMTok\prunelayer{0}}
      & \methodhead{FastV\prunelayer{2}} & \methodhead{DART\prunelayer{0}} & \methodhead{DivPrune\prunelayer{0}}
      & \methodhead{SIEVE\prunelayer{3}} & \methodhead[0.65in]{SparseVLM\prunelayer{3,7,16}}
      & \methodhead{SPARE\prunelayer{0}} & \methodhead{SVDPrune\prunelayer{0}}
      & \methodhead{PruneSID\prunelayer{0}}
      & \ourshead{DuaCE-N\prunelayer{0}}
      & \ourshead{DuaCE-R\prunelayer{0+V}}
      & \ourshead{DuaCE-A\prunelayer{0+V}} \\
      \specialrule{\lightrulewidth}{\aboverulesep}{0pt}
      \multicolumn{15}{@{}c@{}}{\ratebar{red!8}{Retain 5\% of visual tokens}} \\
      Image Cls.\,(5) & Recall@1 & 59.4 & \dn{43.9}{15.6} & \dn{28.0}{31.4} & \dn{47.8}{11.6} & \dn{50.2}{9.3} & \dn{40.1}{19.3} & \dn{38.1}{21.3} & \dn{47.5}{11.9} & \dn{39.9}{19.5} & \dn{47.4}{12.0} & \ourscell{\dn{51.5}{7.9}} & \ourscell{\udn{52.4}{7.1}} & \ourscell{\bdn{54.0}{5.4}} \\
      Image Ret.\,(5) & Recall@1 & 68.2 & \dn{45.9}{22.3} & \dn{30.2}{38.0} & \dn{47.7}{20.5} & \dn{48.5}{19.7} & \dn{37.4}{30.8} & \dn{46.8}{21.4} & \dn{50.7}{17.5} & \dn{41.4}{26.8} & \dn{52.3}{15.9} & \ourscell{\dn{58.3}{9.9}} & \ourscell{\bdn{59.7}{8.5}} & \ourscell{\udn{59.1}{9.1}} \\
      Image QA\,(5) & Recall@1 & 74.3 & \dn{60.2}{14.1} & \dn{36.2}{38.0} & \dn{63.2}{11.1} & \dn{63.9}{10.4} & \dn{61.0}{13.2} & \udn{64.5}{9.7} & \dn{58.0}{16.3} & \dn{52.2}{22.0} & \dn{59.5}{14.7} & \ourscell{\dn{62.8}{11.5}} & \ourscell{\dn{64.4}{9.9}} & \ourscell{\bdn{64.9}{9.4}} \\
      Image Loc.\,(4) & Recall@1 & 91.3 & \dn{42.8}{48.5} & \dn{20.7}{70.7} & \dn{54.2}{37.1} & \dn{47.6}{43.7} & \dn{28.8}{62.5} & \dn{50.2}{41.1} & \dn{60.0}{31.4} & \dn{52.3}{39.0} & \dn{59.0}{32.3} & \ourscell{\udn{76.0}{15.3}} & \ourscell{\bdn{76.1}{15.2}} & \ourscell{\dn{74.1}{17.3}} \\
      VisDoc\,(5) & nDCG@5 & 80.9 & \dn{64.1}{16.8} & \dn{21.3}{59.6} & \dn{69.1}{11.8} & \dn{69.0}{11.9} & \udn{69.8}{11.0} & \dn{35.2}{45.7} & \dn{61.3}{19.6} & \dn{50.4}{30.5} & \dn{64.4}{16.5} & \ourscell{\dn{65.1}{15.8}} & \ourscell{\dn{68.1}{12.8}} & \ourscell{\bdn{73.4}{7.5}} \\
      \textit{Overall}\,(24) & Mean & 74.1 & \dn{51.7}{22.4} & \dn{27.6}{46.6} & \dn{56.5}{17.6} & \dn{56.2}{17.6} & \dn{48.2}{25.9} & \dn{46.8}{27.3} & \dn{55.3}{18.8} & \dn{47.0}{27.1} & \dn{56.4}{17.7} & \ourscell{\dn{62.2}{11.9}} & \ourscell{\udn{63.6}{10.5}} & \ourscell{\bdn{64.7}{9.4}} \\
      \specialrule{\lightrulewidth}{\aboverulesep}{0pt}
      \multicolumn{15}{@{}c@{}}{\ratebar{orange!10}{Retain 10\% of visual tokens}} \\
      Image Cls.\,(5) & Recall@1 & 59.4 & \dn{50.7}{8.7} & \dn{33.2}{26.3} & \dn{54.7}{4.7} & \dn{54.5}{4.9} & \dn{54.2}{5.2} & \dn{44.9}{14.5} & \dn{52.3}{7.2} & \dn{48.3}{11.1} & \dn{51.0}{8.4} & \ourscell{\dn{54.7}{4.8}} & \ourscell{\udn{54.9}{4.6}} & \ourscell{\bdn{56.1}{3.4}} \\
      Image Ret.\,(5) & Recall@1 & 68.3 & \dn{56.9}{11.4} & \dn{41.6}{26.6} & \dn{60.1}{8.2} & \dn{59.6}{8.7} & \dn{54.6}{13.7} & \dn{55.7}{12.5} & \dn{61.1}{7.2} & \dn{56.3}{12.0} & \dn{57.2}{11.0} & \ourscell{\dn{61.8}{6.5}} & \ourscell{\bdn{64.1}{4.1}} & \ourscell{\udn{63.8}{4.5}} \\
      Image QA\,(5) & Recall@1 & 74.2 & \dn{66.9}{7.3} & \dn{47.1}{27.1} & \dn{67.7}{6.5} & \dn{68.5}{5.7} & \dn{68.7}{5.5} & \dn{68.8}{5.4} & \dn{65.8}{8.3} & \dn{62.4}{11.8} & \dn{62.3}{11.9} & \ourscell{\dn{68.3}{5.9}} & \ourscell{\udn{68.8}{5.3}} & \ourscell{\bdn{70.2}{4.0}} \\
      Image Loc.\,(4) & Recall@1 & 91.3 & \dn{61.6}{29.7} & \dn{39.0}{52.4} & \dn{70.3}{21.0} & \dn{64.9}{26.4} & \dn{51.6}{39.7} & \dn{64.4}{26.9} & \dn{74.7}{16.7} & \dn{70.1}{21.3} & \dn{70.8}{20.5} & \ourscell{\bdn{81.9}{9.4}} & \ourscell{\dn{80.6}{10.7}} & \ourscell{\udn{81.0}{10.3}} \\
      VisDoc\,(5) & nDCG@5 & 80.9 & \dn{72.7}{8.2} & \dn{39.5}{41.3} & \dn{73.9}{7.0} & \dn{74.8}{6.0} & \udn{76.0}{4.9} & \dn{53.8}{27.1} & \dn{72.4}{8.5} & \dn{66.8}{14.1} & \dn{69.4}{11.4} & \ourscell{\dn{74.8}{6.1}} & \ourscell{\dn{75.8}{5.1}} & \ourscell{\bdn{78.6}{2.3}} \\
      \textit{Overall}\,(24) & Mean & 74.1 & \dn{61.8}{12.4} & \dn{40.1}{34.0} & \dn{65.1}{9.0} & \dn{64.5}{9.6} & \dn{61.4}{12.7} & \dn{57.2}{16.9} & \dn{64.9}{9.3} & \dn{60.4}{13.7} & \dn{61.8}{12.3} & \ourscell{\dn{67.7}{6.4}} & \ourscell{\udn{68.4}{5.8}} & \ourscell{\bdn{69.5}{4.6}} \\
      \specialrule{\lightrulewidth}{\aboverulesep}{0pt}
      \multicolumn{15}{@{}c@{}}{\ratebar{green!8}{Retain 12.5\% of visual tokens}} \\
      Image Cls.\,(5) & Recall@1 & 59.4 & \dn{52.8}{6.7} & \dn{35.7}{23.7} & \dn{55.5}{3.9} & \dn{55.5}{3.9} & \dn{55.6}{3.9} & \dn{48.1}{11.3} & \dn{53.7}{5.7} & \dn{50.4}{9.0} & \dn{52.0}{7.4} & \ourscell{\dn{55.5}{4.0}} & \ourscell{\udn{55.7}{3.8}} & \ourscell{\bdn{57.7}{1.8}} \\
      Image Ret.\,(5) & Recall@1 & 68.2 & \dn{58.3}{9.9} & \dn{45.0}{23.2} & \dn{61.8}{6.4} & \dn{61.5}{6.8} & \dn{57.1}{11.1} & \dn{57.7}{10.5} & \dn{62.7}{5.5} & \dn{58.8}{9.4} & \dn{59.3}{8.9} & \ourscell{\dn{63.0}{5.2}} & \ourscell{\bdn{64.7}{3.5}} & \ourscell{\udn{64.5}{3.7}} \\
      Image QA\,(5) & Recall@1 & 74.2 & \dn{68.4}{5.8} & \dn{51.9}{22.3} & \dn{69.2}{5.0} & \dn{69.2}{5.0} & \dn{69.9}{4.3} & \udn{70.1}{4.0} & \dn{67.8}{6.3} & \dn{65.4}{8.8} & \dn{65.1}{9.1} & \ourscell{\dn{69.8}{4.4}} & \ourscell{\dn{69.1}{5.0}} & \ourscell{\bdn{71.3}{2.9}} \\
      Image Loc.\,(4) & Recall@1 & 91.3 & \dn{64.7}{26.6} & \dn{45.0}{46.3} & \dn{73.6}{17.7} & \dn{68.1}{23.2} & \dn{56.5}{34.8} & \dn{70.5}{20.8} & \dn{76.3}{15.1} & \dn{72.5}{18.8} & \dn{73.2}{18.2} & \ourscell{\bdn{83.7}{7.7}} & \ourscell{\dn{81.8}{9.5}} & \ourscell{\udn{82.3}{9.1}} \\
      VisDoc\,(5) & nDCG@5 & 80.9 & \dn{74.2}{6.7} & \dn{48.8}{32.1} & \dn{75.8}{5.0} & \dn{76.1}{4.8} & \dn{77.5}{3.3} & \dn{60.8}{20.0} & \dn{75.2}{5.7} & \dn{71.1}{9.8} & \dn{72.8}{8.1} & \ourscell{\dn{76.5}{4.4}} & \ourscell{\udn{78.2}{2.7}} & \ourscell{\bdn{79.4}{1.5}} \\
      \textit{Overall}\,(24) & Mean & 74.1 & \dn{63.6}{10.5} & \dn{45.3}{28.8} & \dn{66.9}{7.2} & \dn{65.9}{8.2} & \dn{63.6}{10.5} & \dn{61.1}{13.0} & \dn{66.8}{7.4} & \dn{63.3}{10.8} & \dn{64.1}{10.0} & \ourscell{\dn{69.1}{5.0}} & \ourscell{\udn{69.4}{4.7}} & \ourscell{\bdn{70.6}{3.6}} \\
      \specialrule{\lightrulewidth}{\aboverulesep}{0pt}
      \multicolumn{15}{@{}c@{}}{\ratebar{blue!8}{Retain 15\% of visual tokens}} \\
      Image Cls.\,(5) & Recall@1 & 59.4 & \dn{53.3}{6.1} & \dn{36.9}{22.5} & \dn{56.2}{3.2} & \udn{56.4}{3.0} & \dn{56.2}{3.2} & \dn{49.4}{10.0} & \dn{54.2}{5.2} & \dn{51.3}{8.1} & \dn{52.5}{6.9} & \ourscell{\dn{56.2}{3.1}} & \ourscell{\dn{56.2}{3.2}} & \ourscell{\bdn{58.1}{1.3}} \\
      Image Ret.\,(5) & Recall@1 & 68.2 & \dn{59.2}{9.0} & \dn{46.9}{21.3} & \dn{62.3}{5.9} & \dn{62.4}{5.8} & \dn{58.2}{10.0} & \dn{58.4}{9.8} & \dn{63.1}{5.1} & \dn{60.1}{8.1} & \dn{59.7}{8.5} & \ourscell{\dn{63.7}{4.5}} & \ourscell{\udn{64.8}{3.4}} & \ourscell{\bdn{64.9}{3.4}} \\
      Image QA\,(5) & Recall@1 & 74.2 & \dn{68.9}{5.3} & \dn{55.0}{19.2} & \dn{70.1}{4.1} & \dn{69.9}{4.3} & \dn{70.5}{3.7} & \udn{70.9}{3.3} & \dn{68.9}{5.3} & \dn{67.1}{7.1} & \dn{66.1}{8.1} & \ourscell{\dn{70.8}{3.4}} & \ourscell{\dn{70.1}{4.0}} & \ourscell{\bdn{71.5}{2.6}} \\
      Image Loc.\,(4) & Recall@1 & 91.3 & \dn{72.0}{19.4} & \dn{54.2}{37.1} & \dn{79.2}{12.1} & \dn{75.1}{16.2} & \dn{65.5}{25.9} & \dn{74.6}{16.8} & \dn{81.8}{9.5} & \dn{79.3}{12.0} & \dn{78.5}{12.9} & \ourscell{\bdn{85.7}{5.7}} & \ourscell{\dn{83.2}{8.2}} & \ourscell{\udn{84.6}{6.7}} \\
      VisDoc\,(5) & nDCG@5 & 80.9 & \dn{74.5}{6.3} & \dn{56.9}{24.0} & \dn{76.4}{4.5} & \dn{77.5}{3.3} & \dn{78.4}{2.5} & \dn{64.8}{16.1} & \dn{76.3}{4.5} & \dn{73.5}{7.4} & \dn{74.4}{6.5} & \ourscell{\dn{77.6}{3.3}} & \ourscell{\udn{78.7}{2.2}} & \ourscell{\bdn{79.6}{1.3}} \\
      \textit{Overall}\,(24) & Mean & 74.1 & \dn{65.3}{8.8} & \dn{49.8}{24.3} & \dn{68.4}{5.7} & \dn{68.0}{6.1} & \dn{65.8}{8.3} & \dn{63.1}{11.0} & \dn{68.3}{5.8} & \dn{65.7}{8.4} & \dn{65.7}{8.4} & \ourscell{\udn{70.2}{3.9}} & \ourscell{\dn{70.1}{4.0}} & \ourscell{\bdn{71.2}{2.9}} \\
      \bottomrule
    \end{tabular}%
  }
\end{table*}

\subsection{Variation-Aware Local Token Fusion}
\label{sec:method:fusion}

Rather than uniformly averaging remaining tokens, which blurs distinct semantics much like pixel-space smoothing,
we aggregate unselected tokens within each region using weights aligned with the dominant local direction of variation.
For each group $\mathcal G_g$,
a fixed operator $\Pi$ averages feature channels into fewer dimensions.
We normalize the descriptors as $u_i=\operatorname{nrm}(\Pi x_i)$ and compute their covariance:
\begin{equation}
  \Sigma_g=\frac{1}{|\mathcal G_g|}
  \sum_{i\in\mathcal G_g}(u_i-\bar u_g)(u_i-\bar u_g)^\top.
  \label{eq:method:covariance}
\end{equation}
Here $\bar u_g$ is the mean descriptor, and the leading eigenvector $v_g$ captures the group's principal component.
This component determines how individual tokens contribute to the regional summary.
When the leading eigenvalue is negligible or its relative gap from the second eigenvalue falls below a fixed tolerance,
we set $v_g=0$ to obtain uniform weights.

Each token receives a score $s_i$ along the principal component, with a group-level scale $s_g$ for normalization:
\begin{equation}
  s_i=(u_i-\bar u_g)^\top v_g,\qquad
  s_g=\sqrt{|\mathcal G_g|^{-1}\sum s_i^2}.
  \label{eq:method:axis}
\end{equation}
We convert the normalized scores into positive weights through an affine transformation and clipping, then aggregate the original features:
\begin{equation}
  \begin{aligned}
    m_i&=\operatorname{clip}\!\left(1+\gamma s_i / \max(s_g,\varepsilon),\,m_{\min},m_{\max}\right),\\
    \omega_i&=\frac{m_i}{\sum_{j\in\mathcal G_g}m_j},\qquad
    y_g=\sum_{i\in\mathcal G_g}\omega_i x_i.
  \end{aligned}
  \label{eq:method:fusion}
\end{equation}
The normalized weights sum to one, and each summary is computed as a weighted sum of the original features $x_i$.

\subsection{Position-Aligned Feature Integration}
\label{sec:method:inference}

We apply the sparse matrix $P$ constructed from the selection and fusion operations in \cref{sec:method:selection,sec:method:fusion}
to obtain the compact visual tokens $Y=PX$ before the first LM layer.
The same $P$ aggregates aligned DeepStack features in the same token order.
LM positional encoding retains the position indices of selected tokens and summary anchors.
The pipeline from pixels to embeddings is shown in \cref{fig:method:overview} and in the supplementary material.

\section{Experiments}
\label{sec:experiments}

This section evaluates our method across various architectures on multimodal tasks,
including classification, localization, image retrieval, and visual QA.
We compare our approach with multiple recent methods, conduct ablation studies
and analyze efficiency.

We evaluate subsets of the MMEB benchmark suite~\cite{jiang2025vlm2vec,meng2025vlm2vecv2}
with models~\cite{zhou2026wemm,li2026qwen3vlembedding}.
The subsets span classification, retrieval, QA, visual localization, and visual-document retrieval,
with task scores averaged across categories. We compare
FastV~\cite{fastv}, DART~\cite{dart}, DivPrune~\cite{divprune}, SIEVE~\cite{sieve}, SparseVLM~\cite{sparsevlm},
SPARE~\cite{spare}, SVDPrune~\cite{svdprune}, PruneSID~\cite{prunesid}, and MMTok~\cite{mmtok},
covering importance, coverage, redundancy suppression, subspace reconstruction, and diversity-aware selection.
All methods share the frozen encoder, task samples, and evaluation metrics.
Details are provided in the supplementary material.

\subsection{Main Results}

Table~\ref{tab:main-results} reports the cross-category comparison, with results at 10\% retention summarized in \cref{fig:main-results-radar}.
Retaining 10~\% of tokens maintains approximately 93.8~\% of the dense model's performance (69.5), while compressing to an extreme 5~\% causes a sharp drop.
Our method achieves the highest overall mean across tasks and ratios,
demonstrating the benefit of combining position-preserving summaries with raw details.
Calibrated resizing generally boosts accuracy,
while a fixed ratio remains competitive, and some tasks need a smaller resize ratio than candidates.
Fixed-ratio resizing is competitive on classification and retrieval, while native-resolution encoding performs better on localization.
Improvements are most pronounced in localization. Other methods perform well on QA and document tasks,
matching their reported VLM results,
yet they prune later than our method or require attention maps.
Each category exhibits distinct behavior:
localization degrades most due to spatially distributed evidence,
classification is less sensitive to token count, and document-retrieval performance degrades more gradually under tighter budgets.
Ours-A scores 1.3 points below Dense at 15\% retention on document retrieval.

\subsection{Expand to more models and tasks}
To further evaluate adaptability across modern architectures,
we evaluate WeMM-2B under the same four budgets and Qwen3 on MMEB video tasks.
WeMM prefers fixed-size resizing in Table~\ref{tab:wemm-transfer},
while few-shot calibration may fall short of reflecting its resolution preference.
All variants achieve clear advantages and greater robustness to pruning ratios. Meanwhile,
diversity- or subspace-based methods remain competitive with attention-map-based ones,
yet methods such as SVDPrune show marked weaknesses on certain tasks.
Video results are provided in the supplementary material.
These results show consistent advantages across architectures and tasks.
\newcommand{\wemmhead}[1]{\makebox[0.35in][c]{\strut\fontsize{4.8}{5.2}\selectfont #1}}
\newcommand{\wemmourshead}[1]{\wemmhead{#1}}
\newsavebox{\wemmratetext}
\newcommand{\wemmrate}[2]{\cellcolor{#1}\sbox{\wemmratetext}{\fontsize{4.8}{5.2}\selectfont\textbf{#2}}\raisebox{0pt}[\dimexpr\ht\wemmratetext+2pt\relax][\dimexpr\dp\wemmratetext+2pt\relax]{\usebox{\wemmratetext}}}

\begin{table}[t]
  \centering
  \scriptsize
  \setlength{\tabcolsep}{0pt}
  \setlength{\minrowclearance}{0pt}
  \caption{\textbf{Performance comparison on WeMM-2B.}
    WeMM employs linear token mixers.
    $^\dagger$Attention maps are replaced with cosine similarities computed before the first layer.
  }
  \label{tab:wemm-transfer}
  \resizebox{\columnwidth}{!}{%
    \begin{tabular}{@{}p{0.72in}*{6}{c}|>{\columncolor{blue!3}[.5pt][.5pt]\centering\arraybackslash}p{0.35in}>{\columncolor{blue!3}[.5pt][.5pt]\centering\arraybackslash}p{0.35in}>{\columncolor{blue!3}[.5pt][.5pt]\centering\arraybackslash}p{0.35in}@{}}
      \toprule
      Task & \wemmhead{Dense} & \wemmhead{FastV$^\dagger$} & \wemmhead{PruneSID} & \wemmhead{DivPrune} & \wemmhead{SparseVLM$^\dagger$} & \wemmhead{SVDPrune}
      & \wemmourshead{DuaCE-N} & \wemmourshead{DuaCE-R} & \wemmourshead{DuaCE-A} \\
      \specialrule{\lightrulewidth}{\aboverulesep}{0pt}
      \multicolumn{10}{@{}c@{}}{\wemmrate{red!8}{Retain 5\%}} \\
      Image cls. & 66.0 & 44.5 & 54.3 & 55.0 & 48.6 & 36.3 & \underline{59.6} & 59.2 & \textbf{61.0} \\
      Image QA & 78.8 & 52.9 & 64.1 & 67.5 & 52.3 & 46.4 & 69.3 & \textbf{72.1} & \underline{71.7} \\
      Image ret. & 73.9 & 52.3 & 59.5 & 52.8 & 47.4 & 40.7 & 61.2 & \underline{62.6} & \textbf{63.8} \\
      Image loc. & 95.8 & 62.3 & 72.9 & 58.0 & 50.7 & 58.4 & 83.0 & \underline{84.1} & \textbf{84.4} \\
      VisDoc & 85.3 & 58.1 & 69.1 & 73.4 & 41.7 & 34.1 & 75.1 & \textbf{80.1} & \underline{78.6} \\
      \textit{Overall}\,(24) & 79.3 & 53.7 & 63.6 & 61.5 & 48.0 & 42.6 & 69.1 & \underline{71.1} & \textbf{71.4} \\
      \specialrule{\lightrulewidth}{\aboverulesep}{0pt}
      \multicolumn{10}{@{}c@{}}{\wemmrate{orange!10}{Retain 10\%}} \\
      Image cls. & 66.0 & 49.7 & 56.1 & 60.6 & 52.6 & 45.6 & \underline{62.1} & 61.4 & \textbf{63.6} \\
      Image QA & 78.8 & 59.1 & 65.3 & 71.9 & 59.7 & 55.9 & 73.8 & \textbf{74.9} & \underline{74.9} \\
      Image ret. & 73.9 & 61.7 & 63.9 & 64.8 & 53.8 & 57.2 & 66.1 & \textbf{69.2} & \underline{67.9} \\
      Image loc. & 95.8 & 78.1 & 86.2 & 78.1 & 63.9 & 83.5 & 86.4 & \textbf{89.3} & \underline{89.2} \\
      VisDoc & 85.3 & 68.3 & 72.2 & 78.4 & 57.5 & 57.6 & 79.8 & \textbf{83.8} & \underline{81.6} \\
      \textit{Overall}\,(24) & 79.3 & 62.8 & 68.0 & 70.4 & 57.2 & 59.0 & 73.1 & \textbf{75.2} & \underline{74.9} \\
      \specialrule{\lightrulewidth}{\aboverulesep}{0pt}
      \multicolumn{10}{@{}c@{}}{\wemmrate{green!8}{Retain 12.5\%}} \\
      Image cls. & 66.0 & 51.6 & 56.9 & 61.6 & 55.7 & 48.2 & \textbf{63.5} & 62.0 & \underline{62.7} \\
      Image QA & 78.8 & 61.7 & 66.9 & 74.2 & 62.6 & 59.7 & 74.7 & \underline{75.7} & \textbf{76.2} \\
      Image ret. & 73.9 & 63.5 & 65.9 & 66.0 & 56.1 & 60.9 & 67.9 & \textbf{70.1} & \underline{69.6} \\
      Image loc. & 95.8 & 82.2 & 87.8 & 83.1 & 68.3 & 88.7 & 88.4 & \underline{91.0} & \textbf{91.1} \\
      VisDoc & 85.3 & 70.4 & 74.4 & 79.5 & 61.3 & 64.6 & 81.4 & \textbf{84.5} & \underline{82.7} \\
      \textit{Overall}\,(24) & 79.3 & 65.2 & 69.7 & 72.5 & 60.5 & 63.4 & 74.7 & \textbf{76.1} & \underline{75.8} \\
      \specialrule{\lightrulewidth}{\aboverulesep}{0pt}
      \multicolumn{10}{@{}c@{}}{\wemmrate{blue!8}{Retain 15\%}} \\
      Image cls. & 66.0 & 52.6 & 57.0 & 62.0 & 56.6 & 49.5 & \textbf{64.0} & 62.0 & \underline{63.9} \\
      Image QA & 78.8 & 63.3 & 68.5 & 74.9 & 65.2 & 62.9 & \underline{75.4} & \textbf{76.0} & 75.3 \\
      Image ret. & 73.9 & 64.4 & 66.7 & 66.7 & 57.3 & 62.4 & 68.5 & \textbf{70.5} & \underline{69.9} \\
      Image loc. & 95.8 & 85.1 & 89.5 & 86.5 & 72.0 & \underline{91.3} & 89.5 & \textbf{92.3} & 91.2 \\
      VisDoc & 85.3 & 73.4 & 75.8 & 80.4 & 65.7 & 70.3 & 82.4 & \textbf{85.2} & \underline{83.1} \\
      \textit{Overall}\,(24) & 79.3 & 67.1 & 70.7 & 73.6 & 63.0 & 66.3 & 75.4 & \textbf{76.6} & \underline{76.1} \\
      \bottomrule
    \end{tabular}%
  }
\end{table}

\subsection{Ablation study}
\begin{figure}[t]
  \centering
  \includegraphics[width=\columnwidth]{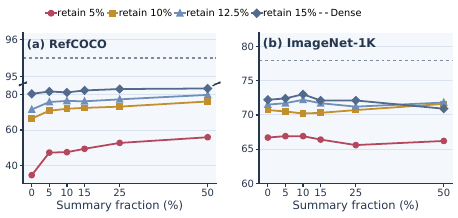}
  \caption{\textbf{Ablation with Qwen3 2B.} Both tasks use R@1.
  }
  \label{fig:summary-selection-ablation}
\end{figure}
\paragraph{Selection and Summary.}
Fig.~\ref{fig:summary-selection-ablation}
isolates the interaction between summary allocation and token retention through controlled experiments under the evaluation setup used for the main table.
Tasks exhibit distinct component dependencies: under extreme compression,
localization performance is sensitive to the summary ratio and drops sharply without summaries,
whereas classification performance is insensitive to this ratio and favors a low value.
This emphasizes the role of summaries in maintaining spatial awareness and the trade-off with detail retention.

\begin{figure}[t]
  \centering
  \includegraphics[width=\columnwidth]{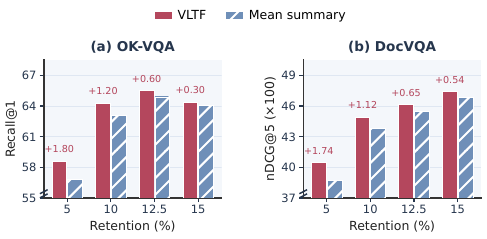}
  \caption{\textbf{VLTF (Variation-aware Local Token Fusion) outperforms mean summaries in Qwen3 2B.}
    OK-VQA (Image QA) reports Recall@1 and DocVQA (VisDoc) reports nDCG@5.
  }
  \label{fig:summary-operator-ablation}
\end{figure}

\paragraph{Summary operator.}
With the same summary ratio, VLTF summaries outperform mean counterparts
in \cref{fig:summary-operator-ablation}.
The average gains across ratios are 0.98 and 1.01 points, with the largest improvements at 5\% retention.
This clearly demonstrates the importance of preserving regional differences rather than
allowing token variance to blend and cancel out.

\subsection{Efficiency analysis}
\begin{table}[t]
  \centering
  \fontsize{5}{5.8}\selectfont
  \setlength{\tabcolsep}{1.2pt}
  \newcommand{\latencydown}[2]{#1\,{\fontsize{3.2}{3.6}\selectfont\textcolor{ForestGreen}{\ensuremath{\downarrow}\,#2}}}
  \newcommand{\latencyup}[2]{#1\,{\fontsize{3.2}{3.6}\selectfont\textcolor{red}{\ensuremath{\uparrow}\,#2}}}
  \caption{\textbf{Qwen3-8B per-sample latency in ms.}
    Batch size 4, BF16, variable-length batching, and FA-2 on MMEBv2 ArxivQA.
  }
  \label{tab:latency}
  \resizebox{\columnwidth}{!}{%
    \begin{tabular}{@{}l|cc|*{5}{c}|cc@{}}
      \toprule
      & \multicolumn{2}{c|}{Dense} & \multicolumn{5}{c|}{Compression methods} & \multicolumn{2}{c@{}}{Ours} \\
      Retain & Total & Encoder & PruneSID & SVD-Prune & SPARE & DivPrune & Uniform & Ours-N & Ours-A \\
      \midrule
      5\% & 263.4 & 94.3 & \latencydown{137.0}{126.4} & \latencydown{136.7}{126.7} & \latencydown{148.4}{115.0} & \latencydown{130.5}{132.9} & \latencydown{\underline{118.7}}{144.7} & \latencydown{135.7}{127.7} & \latencydown{\textbf{58.6}}{204.8} \\
      12.5\% & 263.4 & 94.3 & \latencydown{154.0}{109.4} & \latencydown{139.3}{124.1} & \latencydown{192.7}{70.7} & \latencydown{137.8}{125.6} & \latencydown{\underline{121.5}}{141.9} & \latencydown{139.1}{124.3} & \latencydown{\textbf{87.7}}{175.7} \\
      \bottomrule
    \end{tabular}
  }
\end{table}

To assess real-world deployment,
we benchmark efficiency across methods with common optimizations.
All methods speed up the LM relative to selector overhead in Table~\ref{tab:latency},
while our resizing stage overcomes the fixed cost of the vision encoder.
Since selector overhead scales with candidate and selected counts,
NMS-based SPARE and resize-based methods incur rapidly rising latency at higher retention.

\section{Conclusion}
\label{sec:conclusion}

In this paper, we analyzed the transferability issues of VLM pruning methods
and examined visual information flow in multimodal embedding models.
These findings motivated \textsc{DuaCE} which reduces pixel-space redundancy with asymmetric budgets
and combines feature-space token selection with regional summaries. Our experiments analyze the performance of different methods across tasks beyond QA and show the broad advantage of our approach.
However, the current calibration of resize ratios and budgets still relies on heuristic metrics.
Future work could explore lightweight routers that adapt these parameters to individual inputs.

\subsection*{LLM Usage Statement}
ChatGPT (OpenAI) was used to assist with editing and refining author-written manuscript text,
including language, organization, formatting, and the presentation of related work.
These uses supported manuscript preparation and revision, with the authors responsible
for deciding whether and how to incorporate the suggestions.
The authors retain full responsibility for all submitted content,
including the methodology, experimental results, interpretations,
conclusions, and the accuracy and appropriateness of the text and references.

{
  \small
  \bibliographystyle{ieeenat_fullname}
  \bibliography{main,supplement-references}
}

\clearpage
\appendix
\maketitlesupplementary
\section{Algorithm Details}
\label{sec:supp:algorithm}

Algorithm~\ref{alg:method} details the visual token compression procedure with the notation defined in \cref{sec:method}.
\begin{algorithm}[H]
\caption{\textsc{DuaCE}: Visual token compression}
\label{alg:method}
\small
\begin{tabular}{@{}r@{\quad}p{0.87\columnwidth}@{}}
 & \textbf{Input:} image $I$, task $t$, side $s$, calibrated budget policy.\\
 & \textbf{Output:} compact features $Y$, aligned $Y^{(\ell)}$, and support coordinates.\\[2pt]
1 & Look up $(\rho,q)$ for $(t,s)$ and the operating budget.\\
2 & Compute native-grid target $K$ by Eq.~\eqref{eq:method:budget}.\\
3 & Resize $I$ at $q$; encode $X$ and aligned $X^{(\ell)}$.\\
4 & \textbf{if} $N_r=K$ \textbf{then} $P\gets I_{N_r}$; keep coordinates.\\
5 & \textbf{else}\\
6 & \quad Choose $C$ summary cells ($C=K$ for the pooling fallback); protect their center anchors and define $\mathcal U$.\\
7 & \quad Set the detail budget $k\gets K-C$.\\
8 & \quad Initialize $\mathcal S\gets\varnothing$.\\
9 & \quad \textbf{if} $k>0$ \textbf{then}\\
10 & \qquad Compute weighted features $Z$, regional references $A$, and conditional kernel $G$ by Eqs.~\eqref{eq:method:geometry}--\eqref{eq:method:kernel}.\\
11 & \qquad Initialize candidate scores $d_i\gets G_{ii}+\lambda$.\\
12 & \qquad \textbf{for} $j=1,\ldots,k$ \textbf{do}\\
13 & \qquad\quad Select $i^*=\arg\max_{i\in\mathcal U\setminus\mathcal S}d_i$.\\
14 & \qquad\quad Add $i^*$ to $\mathcal S$; compute its kernel column and update candidate scores with incremental Cholesky.\\
15 & \qquad \textbf{end for}\\
16 & \quad \textbf{end if}\\
17 & \quad Form residual groups $\mathcal G_g=\mathcal C_g\setminus\mathcal S$.\\
18 & \quad Compute canonical directions and $\omega_i$ by Eqs.~\eqref{eq:method:covariance}--\eqref{eq:method:fusion}.\\
19 & \quad Build $P$ from summary weights and detail singletons; sort rows by native support coordinates.\\
20 & \textbf{end if}\\
21 & Compute $Y=PX$ and $Y^{(\ell)}=PX^{(\ell)}$.\\
22 & Return $Y$, $Y^{(\ell)}$, and support coordinates.\\
\end{tabular}
\end{algorithm}

\section{Models and Benchmark Tasks}
\label{sec:supp:models-tasks}

\subsection{Multimodal Embedding Backbones}

\begin{figure*}[t]
  \centering
  \includegraphics[width=\textwidth]{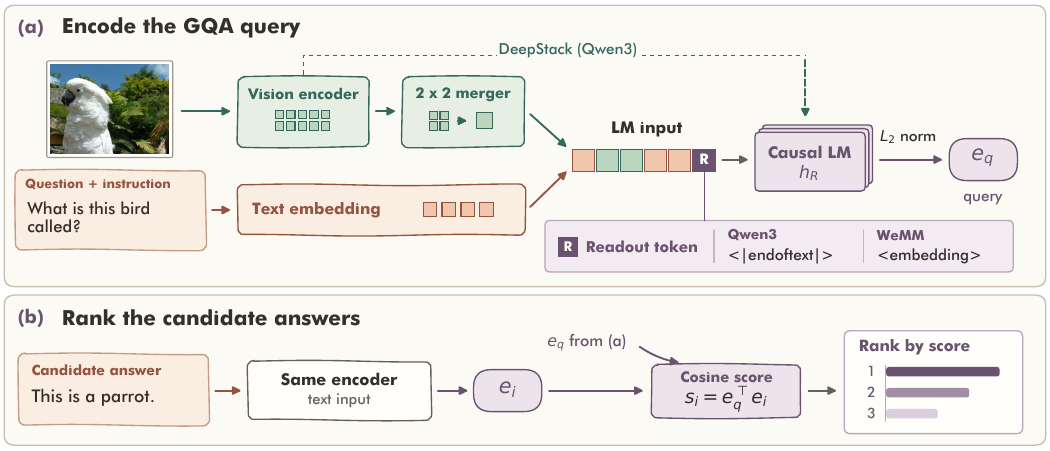}
  \caption{\textbf{A sample inference path for multimodal embeddings.}
  (a) A GQA image and question are converted into visual and text tokens; the final readout state yields a normalized embedding.
  The dashed path denotes Qwen3 DeepStack connections.
  (b) Candidate answers are encoded independently and compared with the query vector.
  The displayed answer is the annotated target. The bars illustrate descending score order.
  Token counts and feature colors are schematic, and chat delimiters are omitted.}
  \label{fig:supp:inference}
\end{figure*}

Qwen3-VL-Embedding and WeMM-Embedding represent each input with a single vector~\cite{li2026qwen3vlembedding,zhou2026wemm}.
An input can contain an image, text, or both, together with a task instruction.
The query and each corpus candidate pass through the encoder independently.
Their normalized embeddings are compared by a dot product, which equals cosine similarity.
The corpus representations can therefore be computed once and reused across queries.
Figure~\ref{fig:supp:inference} follows one image-question pair through this interface.

\paragraph{Qwen3-VL-Embedding.}
The family provides 2B and 8B models with 28 and 36 LM layers and full embedding dimensions of 2,048 and 4,096, respectively~\cite{li2026qwen3vlembedding}.
The Qwen3-VL backbone encodes an image with a vision transformer and merges each $2\times2$ group of visual features into one LM token~\cite{bai2025qwen3vl}.
DeepStack additionally injects intermediate visual features into early LM layers; interleaved multimodal rotary embeddings retain spatial and temporal coordinates.
The embedding model appends \texttt{<|endoftext|>} and reads its final hidden state after causal processing~\cite{li2026qwen3vlembedding}.
The main accuracy comparison uses the 2B model, while the latency comparison uses the 8B model.

\paragraph{WeMM-Embedding.}
WeMM provides 2B, 4B, and 9B models built on Qwen3.5~\cite{zhou2026wemm}.
The model appends a dedicated \texttt{<embedding>} token to the multimodal sequence and L2-normalizes its final hidden state.
Its training combines large-scale multimodal alignment with curated fine-tuning, relevance supervision, and distillation.
Matryoshka training supports shorter embedding vectors through prefix truncation and normalization.
The WeMM-2B checkpoint used for the transfer comparison has 24 LM layers and a hidden dimension of 2,048.
Its decoder repeats three linear-attention layers followed by one full-attention layer.
Unlike the Qwen3 checkpoint, its visual configuration has no DeepStack feature injections.
These differences motivate a common compression interface at the visual-token sequence rather than an architecture-specific attention map.

\subsection{MMEB-V2 and the Evaluated Task Groups}

\begin{figure*}[t]
  \centering
  \includegraphics[width=\textwidth]{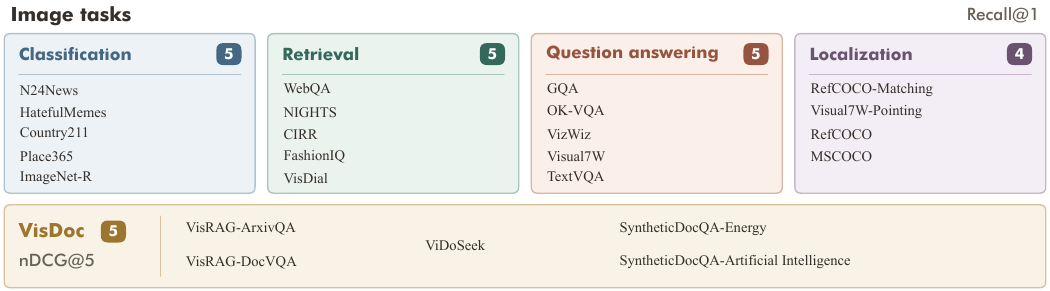}
  \caption{\textbf{Task groups in the main accuracy comparison.}
  The four image groups contain 19 tasks in total. VisDoc comprises five document retrieval subsets.
  The number beside each group name gives its task count.}
  \label{fig:supp:task-groups}
\end{figure*}

MMEB-V2 extends MMEB from image-text embedding to images, videos, and visual documents~\cite{jiang2025vlm2vec,meng2025vlm2vecv2}.
The complete benchmark contains 78 tasks across nine categories, including video classification, video QA, video retrieval, and moment retrieval.
Figure~\ref{fig:supp:task-groups} lists the 24 image and visual-document tasks in the main accuracy comparison.
The same retrieval interface accommodates class labels, answer texts, images, image regions, and document images as candidates.

\begin{figure*}[t]
  \centering
  \includegraphics[width=\textwidth]{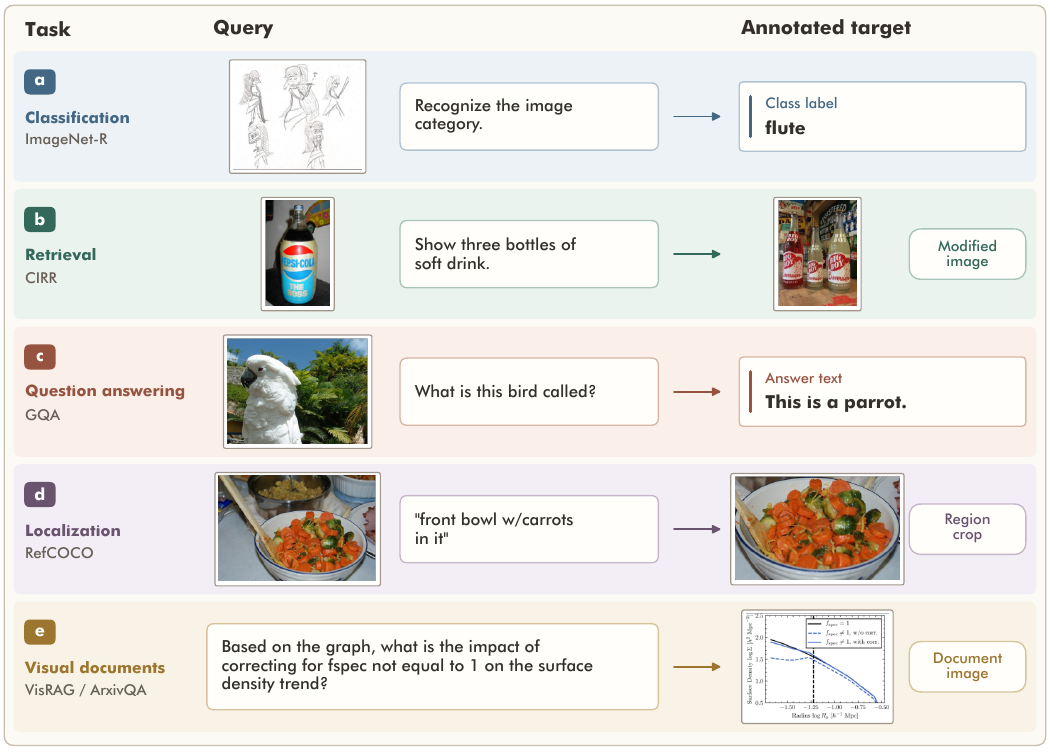}
  \caption{\textbf{Actual evaluation examples for the five task groups.}
  Each row pairs a query with an annotated relevant target from ImageNet-R, CIRR, GQA, RefCOCO, or the VisRAG ArxivQA subset.
  The A100 query rows are 2, 0, 0, 1, and 0, respectively (zero-based).
  The classification instruction is abridged. Arrows denote annotated relevance.}
  \label{fig:supp:task-examples}
\end{figure*}

\paragraph{Image classification.}
An image query is matched to a textual class label.
ImageNet-R contains non-photographic renditions of object categories~\cite{hendrycks2021imagenetr}.
The sketch in Fig.~\ref{fig:supp:task-examples}(a) is paired with the label \emph{flute}.
This task tests whether the embedding preserves category information across changes in visual style.

\paragraph{Image retrieval.}
The query specifies a target image through visual content, text, or their combination.
CIRR uses a reference image and a modification sentence~\cite{liu2021cirr}.
In Fig.~\ref{fig:supp:task-examples}(b), the reference contains one bottle, while the instruction requests three bottles of soft drink.
The relevant candidate must satisfy the requested change while retaining the underlying object concept.

\paragraph{Image question answering.}
An image and question form the query, and answer texts form the candidate set.
The GQA example asks which bird appears in the image~\cite{hudson2019gqa}; its annotated answer is \emph{This is a parrot.}
Evaluation ranks answer embeddings rather than generating an answer string.
The image supplies the evidence, and the question determines which evidence the representation must retain.

\paragraph{Image localization.}
The query combines a scene with a referring expression, and the target is an image region.
The RefCOCO example requests the front bowl containing carrots~\cite{yu2016refcoco}.
Its positive candidate is the corresponding crop stored in the evaluation dataset.
The retrieval formulation requires the embedding to distinguish the requested object from nearby regions with similar appearance.

\paragraph{Visual-document retrieval.}
A textual query is matched to a document image, which can contain text, plots, tables, or diagrams.
The ArxivQA example in Fig.~\ref{fig:supp:task-examples}(e) comes from the VisRAG retrieval conversion~\cite{li2024arxivqa,yu2025visrag}.
The query asks about a correction to a surface-density trend, and the relevant candidate is the scientific plot containing those curves.
Here the visual evidence resides on the corpus side.

\paragraph{Metrics and aggregation.}
The four image groups use Recall@1, and VisDoc uses nDCG@5; all displayed scores are multiplied by 100.
Each category score averages its constituent tasks.
Overall averages all 24 task scores, so localization contributes four tasks and each other group contributes five:
\begin{equation}
  \overline m_g=\frac{1}{|\mathcal T_g|}\sum_{t\in\mathcal T_g}m_t,
  \qquad
  \overline m_{\mathrm{all}}=\frac{1}{24}\sum_g |\mathcal T_g|\,\overline m_g.
  \label{eq:supp:aggregation}
\end{equation}

\section{Experimental Setup}
\label{sec:supp:eval-config}

\paragraph{Runtime and preprocessing.}
We evaluate each shard on one NVIDIA A100 PCIe GPU (40\,GB) with driver 570.133.20.
The software stack uses PyTorch~\cite{paszke2019pytorch} 2.13.0 and TorchVision 0.28.0, both built for CUDA 12.6, with Transformers 5.17.0 and Triton 3.7.1.
We use BF16 inference, enable TF32 for eligible FP32 operations, and set the evaluation seed to 20261102.
FlashAttention-2~\cite{dao2024flashattention2} 2.8.3 handles full attention on packed variable-length sequences. Liger Kernel~\cite{hsu2024liger} 0.8.3 supplies fused operators, including RMS normalization.
WeMM also uses Flash Linear Attention~\cite{yang2024fla} 0.5.2 and \texttt{causal-conv1d} 1.7.0 for its gated-delta layers.

Both processors cap the input sequence at 8,192 tokens.
We pack variable-length sequences in both the vision encoder and the language model. Images with different grid shapes share a batch, and the evaluator precomputes grid and sequence metadata. The accuracy runs use eager execution with model compilation and CUDA graphs disabled.
The Qwen3 resize rerun uses four I/O workers for decoding and asynchronous output transfer at a pipeline depth of two. Persistent embedding caching is disabled.

\paragraph{Image decoding and resizing.}
\emph{Native input.} NVIDIA DALI~\cite{nvidia2026dali} 2.3.0 decodes each image into an RGB tensor on the GPU.
The Transformers image processor computes the native height and width with \texttt{smart\_resize}.
It rounds each dimension to the nearest multiple of 32 pixels, the width of two $16$-pixel patches.
If the rounded area exceeds the maximum or falls below the minimum, it scales both original dimensions by a common factor, then rounds down or up to multiples of 32, respectively.
The pixel-area bounds are $[4{,}096, 1{,}843{,}200]$ for Qwen3-2B and $[65{,}536, 8{,}388{,}608]$ for WeMM-2B.
TorchVision 0.28.0 resamples the decoded tensor to this size on CUDA with bicubic interpolation and antialiasing enabled.
The processor then divides RGB values by 255, normalizes each channel with mean and standard deviation 0.5, and packs $16\times16$ patches.

\emph{Candidate input.} For a candidate area fraction $q$, we multiply each native merged-grid dimension by $\sqrt q$, round to the nearest integer (ties up), and clamp it between one and its native size.
Each resulting grid cell spans $32\times32$ pixels. If the grid changes, we unpack the normalized patches into image tensors and call PyTorch 2.13.0 \texttt{interpolate} on CUDA in FP32 with autocast disabled, bicubic interpolation, \texttt{align\_corners=False}, and \texttt{antialias=True}.
We cast the result back to the input dtype, repack the patches in their original spatial order, and update the grid and visual placeholders before the vision encoder. An unchanged grid reuses its pixels directly.

\paragraph{Batching and timing.}
The main Qwen3-2B run used up to 24 records and 49,152 tokens per batch with two prefetched batches (192 shards).
For 47 further shards, the token cap was 32,768. Batch limits of 16, 8, and 4 records used prefetch depths of 1, 1, and 0, respectively. One shard used 4 records, 12,288 tokens, and no prefetch.
The runtime reserves 2\,GiB of free GPU memory, then divides the visual workspace allowance across the active and prefetched batches. The allowance was 65\% of the remaining free memory, or 30\% for the last shard.
WeMM-2B used a 16,384-token batch cap and a workspace fraction of 0.50, with up to eight records and one prefetched batch, or two records and zero or one prefetched batch.
These limits govern batching across records. A prefetch depth of zero still uses DALI for decoding. Within each model comparison, all methods share the task records, model weights, embedding head, and retrieval scorer.

The Qwen3-8B ArxivQA latency trace uses 48 records in batches of four, with two warm-up batches and CUDA events around the encoder call. This interval covers the vision encoder, token compression, and the language model. Model loading and batch preparation precede the timed interval.

\paragraph{Compression budgets.}
The reported 5\%, 10\%, 12.5\%, and 15\% settings denote the final visual-token retention
ratio relative to the dense visual sequence.
DuaCE-N uses the native processor grid ($q=1$),
DuaCE-R uses one quarter of its area ($q=0.25$),
and DuaCE-A reads the calibrated task-specific fraction.
For each image-bearing query or corpus item,
the final LM token count is computed from the native grid at the target retention rate.
For example, Qwen3-2B on CIRR at 10\% retention encodes
a 25\% candidate grid and passes about 40\% of those candidates to the LM.
The selected detail tokens preserve native support coordinates,
while regional summaries use the same coordinate convention before entry to the language model.

For adaptive calibration, we use 32 samples from each task and encoding side.
For every candidate resize fraction $q$, we compare the normalized embedding produced after resizing with the native embedding and select the smallest fraction whose cosine similarity exceeds a fixed threshold.
This criterion chooses the most aggressive resize that preserves the embedding direction within the prescribed tolerance.
Qwen3 and WeMM use different processor grids and input-size configurations, so the calibration is performed separately for the two model families.
All calibration policies are obtained with the 2B checkpoint of each family and then reused by the larger model in that family.

\section{Supplementary Experiments}
\label{sec:supp:additional-experiments}

\subsection{Generalization across Model and Tasks}
\paragraph{Transfer across model scales.}
We further evaluate Qwen3-VL-Embedding-8B and WeMM-Embedding-4B on the same 24-task benchmark and the four final visual-token retention rates.
The Qwen3-8B run transfers the native, fixed-resize, and adaptive-resize configurations from the 2B evaluation, while the WeMM-4B run uses the same compression interface on its 4B backbone.
Each category entry is the unweighted mean of its constituent task scores; Overall averages all 24 tasks. Dense is repeated across rates because it does not prune visual tokens.
The two tables report these model-transfer results directly.

\newcommand{\qwenDn}[2]{#1\,{\fontsize{3.6}{4.1}\selectfont\textcolor{black!65}{\ensuremath{\scriptstyle\downarrow}\,#2}}}
\newcommand{\qwenBd}[2]{\textbf{#1}\,{\fontsize{3.6}{4.1}\selectfont\textcolor{black!65}{\ensuremath{\scriptstyle\downarrow}\,#2}}}
\newcommand{\qwenUd}[2]{\underline{#1}\,{\fontsize{3.6}{4.1}\selectfont\textcolor{black!65}{\ensuremath{\scriptstyle\downarrow}\,#2}}}
\newcommand{\qwenHead}[2][0.54in]{\makebox[#1][c]{\strut #2}}
\newsavebox{\qwenRateBox}
\newcommand{\qwenRate}[2]{\cellcolor{#1}\sbox{\qwenRateBox}{\textbf{#2}}\raisebox{0pt}[\dimexpr\ht\qwenRateBox+2pt\relax][\dimexpr\dp\qwenRateBox+2pt\relax]{\usebox{\qwenRateBox}}}
\begin{table*}[t]
  \centering
  \scriptsize
  \setlength{\tabcolsep}{0pt}
  \caption{\textbf{Qwen3-VL-Embedding 8B model extension.} Mean score for the five task groups and the 24-task average at each final visual-token retention rate. Dense is the uncompressed reference; small arrows show the absolute decrease from Dense.}
  \label{tab:supp:qwen8b-extension}
  \resizebox{\textwidth}{!}{%
    \begin{tabular}{@{}p{0.72in}p{0.45in}|*{10}{c}|*{3}{>{\columncolor{blue!3}[0pt][0pt]}c}@{}}
      \toprule
      Task & Metric & \qwenHead{Dense} & \qwenHead{MMTok} & \qwenHead{FastV} & \qwenHead{DART} & \qwenHead{DivPrune} & \qwenHead{SIEVE} & \qwenHead[0.65in]{SparseVLM} & \qwenHead{SPARE} & \qwenHead{SVDPrune} & \qwenHead{PruneSID} & \qwenHead{DuaCE-N} & \qwenHead{DuaCE-R} & \qwenHead{DuaCE-A} \\
      \specialrule{\lightrulewidth}{\aboverulesep}{0pt}
      \multicolumn{15}{@{}c@{}}{\qwenRate{red!8}{Retain 5\% of visual tokens}} \\
      Image Cls.\,(5) & Recall@1 & 65.2 & \qwenDn{48.8}{16.4} & \qwenDn{37.0}{28.2} & \qwenDn{50.3}{14.9} & \qwenDn{52.3}{12.9} & \qwenDn{45.5}{19.7} & \qwenDn{37.7}{27.5} & \qwenDn{48.3}{16.9} & \qwenDn{41.2}{24.0} & \qwenDn{51.9}{13.3} & \qwenDn{53.8}{11.4} & \qwenUd{55.2}{10.0} & \qwenBd{56.1}{9.1} \\
      Image Ret.\,(5) & Recall@1 & 72.7 & \qwenDn{48.9}{23.8} & \qwenDn{44.2}{28.5} & \qwenDn{50.7}{22.0} & \qwenDn{51.7}{21.0} & \qwenDn{49.6}{23.1} & \qwenDn{50.3}{22.4} & \qwenDn{52.3}{20.4} & \qwenDn{42.4}{30.3} & \qwenDn{55.7}{17.0} & \qwenDn{62.6}{10.1} & \qwenBd{63.9}{8.8} & \qwenUd{63.1}{9.6} \\
      Image QA\,(5) & Recall@1 & 79.6 & \qwenDn{62.1}{17.5} & \qwenDn{50.4}{29.2} & \qwenDn{65.1}{14.5} & \qwenDn{65.3}{14.3} & \qwenDn{67.8}{11.8} & \qwenDn{67.9}{11.7} & \qwenDn{56.0}{23.6} & \qwenDn{50.8}{28.8} & \qwenDn{63.5}{16.1} & \qwenDn{64.6}{15.0} & \qwenUd{68.0}{11.6} & \qwenBd{68.2}{11.4} \\
      Image Loc.\,(4) & Recall@1 & 94.0 & \qwenDn{50.1}{43.9} & \qwenDn{47.8}{46.2} & \qwenDn{59.2}{34.8} & \qwenDn{52.3}{41.7} & \qwenDn{49.6}{44.4} & \qwenDn{56.4}{37.6} & \qwenDn{63.7}{30.3} & \qwenDn{50.9}{43.1} & \qwenDn{64.7}{29.3} & \qwenBd{83.4}{10.6} & \qwenUd{81.9}{12.1} & \qwenDn{79.8}{14.2} \\
      VisDoc\,(5) & nDCG@5 & 84.1 & \qwenDn{62.6}{21.5} & \qwenDn{53.6}{30.5} & \qwenDn{68.5}{15.6} & \qwenDn{70.3}{13.8} & \qwenDn{70.4}{13.7} & \qwenDn{33.9}{50.2} & \qwenDn{56.8}{27.3} & \qwenDn{45.5}{38.6} & \qwenDn{65.8}{18.3} & \qwenDn{65.2}{18.9} & \qwenBd{74.2}{9.9} & \qwenUd{73.8}{10.3} \\
      \textit{Overall}\,(24) & Mean & 78.5 & \qwenDn{54.7}{23.8} & \qwenDn{46.5}{32.0} & \qwenDn{58.8}{19.7} & \qwenDn{58.6}{19.9} & \qwenDn{56.9}{21.6} & \qwenDn{48.9}{29.6} & \qwenDn{55.1}{23.4} & \qwenDn{46.0}{32.5} & \qwenDn{60.1}{18.4} & \qwenDn{65.2}{13.3} & \qwenBd{68.1}{10.4} & \qwenUd{67.7}{10.8} \\
      \specialrule{\lightrulewidth}{\aboverulesep}{0pt}
      \multicolumn{15}{@{}c@{}}{\qwenRate{orange!10}{Retain 10\% of visual tokens}} \\
      Image Cls.\,(5) & Recall@1 & 65.2 & \qwenDn{55.8}{9.4} & \qwenDn{43.2}{22.0} & \qwenDn{57.8}{7.4} & \qwenDn{57.8}{7.4} & \qwenDn{56.0}{9.2} & \qwenDn{45.0}{20.2} & \qwenDn{53.7}{11.5} & \qwenDn{49.2}{16.0} & \qwenDn{54.6}{10.6} & \qwenDn{57.4}{7.8} & \qwenUd{58.2}{7.0} & \qwenBd{59.4}{5.8} \\
      Image Ret.\,(5) & Recall@1 & 72.7 & \qwenDn{60.2}{12.5} & \qwenDn{54.6}{18.1} & \qwenDn{63.6}{9.1} & \qwenDn{63.4}{9.3} & \qwenDn{61.5}{11.2} & \qwenDn{58.3}{14.4} & \qwenDn{64.3}{8.4} & \qwenDn{58.7}{14.0} & \qwenDn{63.4}{9.3} & \qwenDn{65.3}{7.4} & \qwenBd{68.3}{4.4} & \qwenUd{67.9}{4.8} \\
      Image QA\,(5) & Recall@1 & 79.6 & \qwenDn{68.9}{10.7} & \qwenDn{58.6}{21.0} & \qwenDn{70.7}{8.9} & \qwenDn{70.9}{8.7} & \qwenBd{73.7}{5.9} & \qwenDn{72.4}{7.2} & \qwenDn{64.5}{15.1} & \qwenDn{60.4}{19.2} & \qwenDn{67.8}{11.8} & \qwenDn{70.3}{9.3} & \qwenDn{73.1}{6.5} & \qwenUd{73.2}{6.4} \\
      Image Loc.\,(4) & Recall@1 & 94.0 & \qwenDn{66.4}{27.6} & \qwenDn{65.8}{28.2} & \qwenDn{73.9}{20.1} & \qwenDn{69.4}{24.6} & \qwenDn{67.0}{27.0} & \qwenDn{70.7}{23.3} & \qwenDn{78.0}{16.0} & \qwenDn{70.1}{23.9} & \qwenDn{78.7}{15.3} & \qwenBd{87.4}{6.6} & \qwenUd{85.7}{8.3} & \qwenDn{85.6}{8.4} \\
      VisDoc\,(5) & nDCG@5 & 84.1 & \qwenDn{69.8}{14.3} & \qwenDn{69.7}{14.4} & \qwenDn{76.8}{7.3} & \qwenDn{76.7}{7.4} & \qwenDn{76.9}{7.2} & \qwenDn{56.9}{27.2} & \qwenDn{71.2}{12.9} & \qwenDn{64.7}{19.4} & \qwenDn{74.3}{9.8} & \qwenDn{73.8}{10.3} & \qwenUd{79.6}{4.5} & \qwenBd{80.4}{3.7} \\
      \textit{Overall}\,(24) & Mean & 78.5 & \qwenDn{64.1}{14.4} & \qwenDn{58.1}{20.4} & \qwenDn{68.4}{10.1} & \qwenDn{67.6}{10.9} & \qwenDn{67.0}{11.5} & \qwenDn{60.2}{18.3} & \qwenDn{65.9}{12.6} & \qwenDn{60.2}{18.3} & \qwenDn{67.3}{11.2} & \qwenDn{70.2}{8.3} & \qwenUd{72.5}{6.0} & \qwenBd{72.8}{5.7} \\
      \specialrule{\lightrulewidth}{\aboverulesep}{0pt}
      \multicolumn{15}{@{}c@{}}{\qwenRate{green!8}{Retain 12.5\% of visual tokens}} \\
      Image Cls.\,(5) & Recall@1 & 65.2 & \qwenDn{57.6}{7.6} & \qwenDn{45.5}{19.7} & \qwenUd{59.9}{5.3} & \qwenDn{59.2}{6.0} & \qwenDn{58.5}{6.7} & \qwenDn{48.3}{16.9} & \qwenDn{55.4}{9.8} & \qwenDn{51.7}{13.5} & \qwenDn{54.9}{10.3} & \qwenDn{58.7}{6.5} & \qwenDn{59.1}{6.1} & \qwenBd{60.5}{4.7} \\
      Image Ret.\,(5) & Recall@1 & 72.7 & \qwenDn{62.0}{10.7} & \qwenDn{56.7}{16.0} & \qwenDn{65.3}{7.4} & \qwenDn{64.9}{7.8} & \qwenDn{63.5}{9.2} & \qwenDn{60.0}{12.7} & \qwenDn{65.7}{7.0} & \qwenDn{61.8}{10.9} & \qwenDn{63.9}{8.8} & \qwenDn{67.5}{5.2} & \qwenBd{68.7}{4.0} & \qwenUd{67.6}{5.1} \\
      Image QA\,(5) & Recall@1 & 79.6 & \qwenDn{70.6}{9.0} & \qwenDn{61.8}{17.8} & \qwenDn{72.7}{6.9} & \qwenDn{72.3}{7.3} & \qwenBd{74.8}{4.8} & \qwenDn{73.8}{5.8} & \qwenDn{67.3}{12.3} & \qwenDn{64.2}{15.4} & \qwenDn{69.0}{10.6} & \qwenDn{72.6}{7.0} & \qwenDn{73.8}{5.8} & \qwenUd{74.7}{4.9} \\
      Image Loc.\,(4) & Recall@1 & 94.0 & \qwenDn{68.4}{25.6} & \qwenDn{69.3}{24.7} & \qwenDn{76.9}{17.1} & \qwenDn{72.2}{21.8} & \qwenDn{70.0}{24.0} & \qwenDn{73.7}{20.3} & \qwenDn{80.6}{13.4} & \qwenDn{74.0}{20.0} & \qwenDn{79.6}{14.4} & \qwenBd{88.6}{5.4} & \qwenDn{86.6}{7.4} & \qwenUd{86.9}{7.1} \\
      VisDoc\,(5) & nDCG@5 & 84.1 & \qwenDn{70.9}{13.2} & \qwenDn{74.8}{9.3} & \qwenDn{78.5}{5.6} & \qwenDn{78.4}{5.7} & \qwenDn{78.4}{5.7} & \qwenDn{64.2}{19.9} & \qwenDn{73.9}{10.2} & \qwenDn{69.6}{14.5} & \qwenDn{75.0}{9.1} & \qwenDn{76.1}{8.0} & \qwenUd{81.5}{2.6} & \qwenBd{81.6}{2.5} \\
      \textit{Overall}\,(24) & Mean & 78.5 & \qwenDn{65.8}{12.7} & \qwenDn{61.3}{17.2} & \qwenDn{70.4}{8.1} & \qwenDn{69.3}{9.2} & \qwenDn{69.0}{9.5} & \qwenDn{63.6}{14.9} & \qwenDn{68.1}{10.4} & \qwenDn{63.8}{14.7} & \qwenDn{68.0}{10.5} & \qwenDn{72.0}{6.5} & \qwenUd{73.4}{5.1} & \qwenBd{73.7}{4.8} \\
      \specialrule{\lightrulewidth}{\aboverulesep}{0pt}
      \multicolumn{15}{@{}c@{}}{\qwenRate{blue!8}{Retain 15\% of visual tokens}} \\
      Image Cls.\,(5) & Recall@1 & 65.2 & \qwenDn{58.2}{7.0} & \qwenDn{46.6}{18.6} & \qwenUd{60.4}{4.8} & \qwenDn{59.8}{5.4} & \qwenDn{59.7}{5.5} & \qwenDn{49.6}{15.6} & \qwenDn{55.7}{9.5} & \qwenDn{52.4}{12.8} & \qwenDn{55.2}{10.0} & \qwenDn{59.9}{5.3} & \qwenDn{60.0}{5.2} & \qwenBd{61.0}{4.2} \\
      Image Ret.\,(5) & Recall@1 & 72.7 & \qwenDn{62.3}{10.4} & \qwenDn{57.5}{15.2} & \qwenDn{65.8}{6.9} & \qwenDn{65.7}{7.0} & \qwenDn{64.5}{8.2} & \qwenDn{61.1}{11.6} & \qwenDn{66.3}{6.4} & \qwenDn{63.1}{9.6} & \qwenDn{64.4}{8.3} & \qwenDn{68.0}{4.7} & \qwenBd{69.0}{3.7} & \qwenUd{68.7}{4.0} \\
      Image QA\,(5) & Recall@1 & 79.6 & \qwenDn{71.7}{7.9} & \qwenDn{64.6}{15.0} & \qwenDn{73.2}{6.4} & \qwenDn{73.6}{6.0} & \qwenBd{76.0}{3.6} & \qwenDn{74.6}{5.0} & \qwenDn{69.4}{10.2} & \qwenDn{66.7}{12.9} & \qwenDn{69.7}{9.9} & \qwenDn{73.4}{6.2} & \qwenDn{74.3}{5.3} & \qwenUd{75.2}{4.4} \\
      Image Loc.\,(4) & Recall@1 & 94.0 & \qwenDn{74.3}{19.7} & \qwenDn{75.9}{18.1} & \qwenDn{82.3}{11.7} & \qwenDn{79.7}{14.3} & \qwenDn{76.9}{17.1} & \qwenDn{79.0}{15.0} & \qwenDn{85.8}{8.2} & \qwenDn{81.8}{12.2} & \qwenDn{84.1}{9.9} & \qwenBd{89.8}{4.2} & \qwenUd{88.3}{5.7} & \qwenDn{87.9}{6.1} \\
      VisDoc\,(5) & nDCG@5 & 84.1 & \qwenDn{71.6}{12.5} & \qwenDn{76.8}{7.3} & \qwenDn{79.3}{4.8} & \qwenDn{79.5}{4.6} & \qwenDn{79.3}{4.8} & \qwenDn{67.5}{16.6} & \qwenDn{76.6}{7.5} & \qwenDn{72.5}{11.6} & \qwenDn{77.2}{6.9} & \qwenDn{78.3}{5.8} & \qwenUd{81.9}{2.2} & \qwenBd{82.3}{1.8} \\
      \textit{Overall}\,(24) & Mean & 78.5 & \qwenDn{67.3}{11.2} & \qwenDn{63.8}{14.7} & \qwenDn{71.8}{6.7} & \qwenDn{71.3}{7.2} & \qwenDn{71.0}{7.5} & \qwenDn{65.8}{12.7} & \qwenDn{70.1}{8.4} & \qwenDn{66.7}{11.8} & \qwenDn{69.5}{9.0} & \qwenDn{73.2}{5.3} & \qwenUd{74.1}{4.4} & \qwenBd{74.5}{4.0} \\
      \bottomrule
    \end{tabular}%
  }
\end{table*}

\newcommand{\wemmDn}[2]{#1}
\newcommand{\wemmBd}[2]{\textbf{#1}}
\newcommand{\wemmUd}[2]{\underline{#1}}
\newcommand{\wemmHead}[2][0.42in]{\makebox[#1][c]{\fontsize{5.6}{6.1}\selectfont\strut #2}}
\newsavebox{\wemmRateBox}
\newcommand{\wemmRate}[2]{\cellcolor{#1}\sbox{\wemmRateBox}{\textbf{#2}}\raisebox{0pt}[\dimexpr\ht\wemmRateBox+2pt\relax][\dimexpr\dp\wemmRateBox+2pt\relax]{\usebox{\wemmRateBox}}}
\begin{table}[t]
  \centering
  \scriptsize
  \setlength{\tabcolsep}{0pt}
  \caption{\textbf{WeMM-Embedding 4B model extension.} Mean score for the five task groups and the 24-task average at each final visual-token retention rate. Dense is the uncompressed reference.}
  \label{tab:supp:wemm4b-extension}
  \resizebox{\columnwidth}{!}{%
    \begin{tabular}{@{}p{0.61in}p{0.42in}|*{9}{c}@{}}
      \toprule
      Task & Metric & \wemmHead{Dense} & \wemmHead{FastV} & \wemmHead{PruneSID} & \wemmHead{DivPrune} & \wemmHead{SparseVLM} & \wemmHead{SVDPrune} & \wemmHead{DuaCE-N} & \wemmHead{DuaCE-R} & \wemmHead{DuaCE-A} \\
      \specialrule{\lightrulewidth}{\aboverulesep}{0pt}
      \multicolumn{11}{@{}c@{}}{\wemmRate{red!8}{Retain 5\% of visual tokens}} \\
      Image Cls.\,(5) & Recall@1 & 67.44 & \wemmDn{51.12}{16.32} & \wemmDn{54.36}{13.08} & \wemmDn{57.34}{10.10} & \wemmDn{49.02}{18.42} & \wemmDn{42.16}{25.28} & \wemmUd{59.48}{7.96} & \wemmDn{58.74}{8.70} & \wemmBd{60.40}{7.04} \\
      Image Ret.\,(5) & Recall@1 & 74.98 & \wemmDn{52.31}{22.67} & \wemmDn{61.61}{13.37} & \wemmDn{55.79}{19.19} & \wemmDn{52.18}{22.80} & \wemmDn{48.47}{26.51} & \wemmDn{62.46}{12.52} & \wemmUd{65.47}{9.51} & \wemmBd{65.76}{9.22} \\
      Image QA\,(5) & Recall@1 & 80.00 & \wemmDn{61.62}{18.38} & \wemmDn{64.06}{15.94} & \wemmDn{71.64}{8.36} & \wemmDn{58.90}{21.10} & \wemmDn{53.12}{26.88} & \wemmDn{72.52}{7.48} & \wemmBd{75.00}{5.00} & \wemmUd{73.96}{6.04} \\
      Image Loc.\,(4) & Recall@1 & 96.35 & \wemmDn{65.27}{31.08} & \wemmDn{81.53}{14.82} & \wemmDn{68.24}{28.11} & \wemmDn{63.98}{32.37} & \wemmDn{70.62}{25.73} & \wemmDn{86.07}{10.28} & \wemmBd{86.59}{9.76} & \wemmUd{86.43}{9.92} \\
      VisDoc\,(5) & nDCG@5 & 86.26 & \wemmDn{64.57}{21.69} & \wemmDn{66.03}{20.23} & \wemmDn{73.46}{12.80} & \wemmDn{35.48}{50.78} & \wemmDn{37.84}{48.42} & \wemmDn{75.29}{10.97} & \wemmBd{80.68}{5.58} & \wemmUd{78.62}{7.64} \\
      \textit{Overall}\,(24) & Mean & 80.37 & \wemmDn{58.71}{21.66} & \wemmDn{64.85}{15.52} & \wemmDn{65.17}{15.20} & \wemmDn{51.41}{28.96} & \wemmDn{49.60}{30.77} & \wemmDn{70.54}{9.83} & \wemmBd{72.74}{7.63} & \wemmUd{72.48}{7.89} \\
      \specialrule{\lightrulewidth}{\aboverulesep}{0pt}
      \multicolumn{11}{@{}c@{}}{\wemmRate{orange!10}{Retain 10\% of visual tokens}} \\
      Image Cls.\,(5) & Recall@1 & 67.44 & \wemmDn{57.26}{10.18} & \wemmDn{55.52}{11.92} & \wemmDn{61.68}{5.76} & \wemmDn{53.64}{13.80} & \wemmDn{50.20}{17.24} & \wemmDn{61.48}{5.96} & \wemmUd{61.84}{5.60} & \wemmBd{62.64}{4.80} \\
      Image Ret.\,(5) & Recall@1 & 74.98 & \wemmDn{64.44}{10.54} & \wemmDn{66.32}{8.66} & \wemmDn{66.99}{7.99} & \wemmDn{57.26}{17.72} & \wemmDn{64.43}{10.55} & \wemmDn{67.41}{7.57} & \wemmBd{70.75}{4.23} & \wemmUd{69.68}{5.30} \\
      Image QA\,(5) & Recall@1 & 80.00 & \wemmDn{69.98}{10.02} & \wemmDn{65.48}{14.52} & \wemmDn{75.40}{4.60} & \wemmDn{64.28}{15.72} & \wemmDn{61.28}{18.72} & \wemmDn{76.84}{3.16} & \wemmUd{76.90}{3.10} & \wemmBd{77.12}{2.88} \\
      Image Loc.\,(4) & Recall@1 & 96.35 & \wemmDn{83.38}{12.97} & \wemmDn{88.31}{8.04} & \wemmDn{85.82}{10.53} & \wemmDn{73.83}{22.52} & \wemmDn{88.50}{7.85} & \wemmDn{89.04}{7.31} & \wemmBd{91.48}{4.87} & \wemmUd{90.91}{5.44} \\
      VisDoc\,(5) & nDCG@5 & 86.26 & \wemmDn{76.34}{9.92} & \wemmDn{70.78}{15.48} & \wemmDn{78.69}{7.57} & \wemmDn{43.95}{42.31} & \wemmDn{61.52}{24.74} & \wemmDn{80.27}{5.99} & \wemmBd{84.85}{1.41} & \wemmUd{82.96}{3.30} \\
      \textit{Overall}\,(24) & Mean & 80.37 & \wemmDn{69.73}{10.64} & \wemmDn{68.49}{11.88} & \wemmDn{73.21}{7.16} & \wemmDn{57.96}{22.41} & \wemmDn{64.22}{16.15} & \wemmDn{74.42}{5.95} & \wemmBd{76.57}{3.80} & \wemmUd{76.07}{4.30} \\
      \specialrule{\lightrulewidth}{\aboverulesep}{0pt}
      \multicolumn{11}{@{}c@{}}{\wemmRate{green!8}{Retain 12.5\% of visual tokens}} \\
      Image Cls.\,(5) & Recall@1 & 67.44 & \wemmDn{58.78}{8.66} & \wemmDn{56.94}{10.50} & \wemmUd{63.24}{4.20} & \wemmDn{55.24}{12.20} & \wemmDn{53.22}{14.22} & \wemmBd{63.28}{4.16} & \wemmDn{61.64}{5.80} & \wemmDn{63.20}{4.24} \\
      Image Ret.\,(5) & Recall@1 & 74.98 & \wemmDn{66.44}{8.54} & \wemmDn{68.02}{6.96} & \wemmDn{68.77}{6.21} & \wemmDn{58.97}{16.01} & \wemmDn{66.82}{8.16} & \wemmDn{69.43}{5.55} & \wemmBd{71.27}{3.71} & \wemmUd{70.81}{4.17} \\
      Image QA\,(5) & Recall@1 & 80.00 & \wemmDn{72.16}{7.84} & \wemmDn{67.10}{12.90} & \wemmDn{77.00}{3.00} & \wemmDn{65.74}{14.26} & \wemmDn{64.16}{15.84} & \wemmUd{77.12}{2.88} & \wemmDn{76.86}{3.14} & \wemmBd{77.30}{2.70} \\
      Image Loc.\,(4) & Recall@1 & 96.35 & \wemmDn{87.50}{8.85} & \wemmDn{90.92}{5.43} & \wemmDn{89.66}{6.69} & \wemmDn{77.66}{18.69} & \wemmDn{92.05}{4.30} & \wemmDn{90.55}{5.80} & \wemmBd{92.52}{3.83} & \wemmUd{92.30}{4.05} \\
      VisDoc\,(5) & nDCG@5 & 86.26 & \wemmDn{78.80}{7.46} & \wemmDn{74.99}{11.27} & \wemmDn{80.86}{5.40} & \wemmDn{49.13}{37.13} & \wemmDn{68.34}{17.92} & \wemmDn{80.86}{5.40} & \wemmBd{85.09}{1.17} & \wemmUd{83.68}{2.58} \\
      \textit{Overall}\,(24) & Mean & 80.37 & \wemmDn{72.12}{8.25} & \wemmDn{70.79}{9.58} & \wemmDn{75.33}{5.04} & \wemmDn{60.67}{19.70} & \wemmDn{67.95}{12.42} & \wemmDn{75.65}{4.72} & \wemmBd{76.85}{3.52} & \wemmUd{76.84}{3.53} \\
      \specialrule{\lightrulewidth}{\aboverulesep}{0pt}
      \multicolumn{11}{@{}c@{}}{\wemmRate{blue!8}{Retain 15\% of visual tokens}} \\
      Image Cls.\,(5) & Recall@1 & 67.44 & \wemmDn{59.76}{7.68} & \wemmDn{57.22}{10.22} & \wemmUd{63.74}{3.70} & \wemmDn{55.96}{11.48} & \wemmDn{54.14}{13.30} & \wemmDn{63.56}{3.88} & \wemmDn{62.40}{5.04} & \wemmBd{63.86}{3.58} \\
      Image Ret.\,(5) & Recall@1 & 74.98 & \wemmDn{67.56}{7.42} & \wemmDn{68.47}{6.51} & \wemmDn{69.41}{5.57} & \wemmDn{59.87}{15.11} & \wemmDn{67.67}{7.31} & \wemmDn{69.78}{5.20} & \wemmBd{71.63}{3.35} & \wemmUd{71.11}{3.87} \\
      Image QA\,(5) & Recall@1 & 80.00 & \wemmDn{73.56}{6.44} & \wemmDn{69.72}{10.28} & \wemmDn{77.10}{2.90} & \wemmDn{67.58}{12.42} & \wemmDn{66.46}{13.54} & \wemmUd{77.62}{2.38} & \wemmBd{77.76}{2.24} & \wemmDn{77.48}{2.52} \\
      Image Loc.\,(4) & Recall@1 & 96.35 & \wemmDn{89.91}{6.44} & \wemmDn{92.06}{4.29} & \wemmDn{91.42}{4.93} & \wemmDn{80.31}{16.04} & \wemmBd{93.62}{2.73} & \wemmDn{91.31}{5.04} & \wemmUd{93.40}{2.95} & \wemmDn{92.72}{3.63} \\
      VisDoc\,(5) & nDCG@5 & 86.26 & \wemmDn{81.04}{5.22} & \wemmDn{78.15}{8.11} & \wemmDn{82.36}{3.90} & \wemmDn{52.89}{33.37} & \wemmDn{73.28}{12.98} & \wemmDn{82.02}{4.24} & \wemmBd{85.59}{0.67} & \wemmUd{84.45}{1.81} \\
      \textit{Overall}\,(24) & Mean & 80.37 & \wemmDn{73.72}{6.65} & \wemmDn{72.33}{8.04} & \wemmDn{76.20}{4.17} & \wemmDn{62.62}{17.75} & \wemmDn{70.09}{10.28} & \wemmDn{76.26}{4.11} & \wemmBd{77.52}{2.85} & \wemmUd{77.31}{3.06} \\
      \bottomrule
    \end{tabular}%
  }
\end{table}

\paragraph{Transfer to video tasks.}
We additionally evaluate Qwen3-VL-Embedding-2B on eight video tasks from MMEB-V2. The set covers video question answering (ActivityNetQA), action classification (K700 and UCF101), video retrieval (Breakfast, DiDeMo, MSR-VTT, and MSVD), and temporal moment retrieval (QVHighlight). We report final retention rates of 10\%, 12.5\%, and 15\%.
For this video extension, DuaCE-A evaluates with calibrated ratios allocation, DuaCE-R uses quarter-area resizing, and DuaCE-N keeps the native video grid.
DuaCE-A has the highest eight-task mean, with gains of 0.44, 1.62, and 1.61 points over the strongest paper baseline at the three rates, respectively.
Resize preferences vary across tasks: fixed resizing performs strongly on DiDeMo and QVHighlight
but degrades Breakfast, while native processing remains competitive on question answering and action classification.

\newcommand{\videoBd}[1]{\textbf{#1}}
\newcommand{\videoUd}[1]{\underline{#1}}
\newcommand{\videoRate}[2]{\cellcolor{#1}\textbf{#2}}
\begin{table}[t]
  \centering
  \scriptsize
  \setlength{\tabcolsep}{1.5pt}
  \caption{\textbf{Video-task extension.} Recall@1 for eight video tasks.
    DuaCE-A is the per-task post-hoc best configuration from the resize and budget sweep.
  }
  \label{tab:supp:video-extension}
  \resizebox{\columnwidth}{!}{%
    \begin{tabular}{@{}l|c|*{3}{c}|>{\columncolor{violet!7}}c>{\columncolor{violet!7}}c>{\columncolor{violet!7}}c@{}}
      \toprule
      Task & Dense & SPARE & SVD-Prune & PruneSID & DuaCE-N & DuaCE-R & DuaCE-A \\
      \specialrule{\lightrulewidth}{\aboverulesep}{0pt}
      \multicolumn{8}{@{}c@{}}{\videoRate{orange!10}{Retain 10\% of visual tokens}} \\
      ActivityNetQA & 76.10 & \videoBd{76.50} & \videoUd{76.40} & 75.50 & 76.10 & 75.30 & 74.90 \\
      Breakfast & 57.27 & 54.50 & 53.81 & \videoBd{55.43} & \videoUd{54.97} & 41.34 & 53.12 \\
      DiDeMo & 57.17 & 57.77 & 56.27 & 57.77 & 57.37 & \videoBd{61.16} & \videoUd{60.36} \\
      K700 & 62.30 & 62.20 & \videoUd{63.10} & 62.60 & \videoUd{63.10} & 60.40 & \videoBd{64.10} \\
      MSR-VTT & 54.60 & 50.60 & 50.20 & 50.90 & 51.80 & \videoUd{52.50} & \videoBd{52.70} \\
      MSVD & 73.88 & \videoUd{73.88} & 72.54 & 73.43 & 73.73 & 72.24 & \videoBd{74.18} \\
      QVHighlight & 76.08 & 74.70 & 73.93 & \videoUd{74.88} & 72.11 & \videoBd{76.55} & 74.70 \\
      UCF101 & 92.40 & 90.50 & 90.10 & \videoBd{91.00} & 90.60 & \videoUd{90.70} & \videoBd{91.00} \\
      \textit{Overall}\,(8) & 68.72 & 67.58 & 67.04 & \videoUd{67.69} & 67.47 & 66.27 & \videoBd{68.13} \\
      \specialrule{\lightrulewidth}{\aboverulesep}{0pt}
      \multicolumn{8}{@{}c@{}}{\videoRate{green!8}{Retain 12.5\% of visual tokens}} \\
      ActivityNetQA & 76.10 & 76.50 & 76.40 & 75.50 & \videoUd{76.60} & 75.60 & \videoBd{77.00} \\
      Breakfast & 57.27 & 54.50 & 53.81 & 55.43 & \videoBd{57.74} & 43.88 & \videoUd{55.66} \\
      DiDeMo & 57.17 & 57.77 & 56.27 & 57.77 & 57.87 & \videoBd{62.05} & \videoUd{61.55} \\
      K700 & 62.30 & 62.20 & 63.10 & 62.60 & \videoUd{63.50} & 60.50 & \videoBd{63.60} \\
      MSR-VTT & 54.60 & 50.60 & 50.20 & 50.90 & \videoUd{52.50} & \videoBd{54.00} & \videoBd{54.00} \\
      MSVD & 73.88 & \videoUd{73.88} & 72.54 & 73.43 & 73.73 & 73.13 & \videoBd{74.93} \\
      QVHighlight & 76.08 & 74.70 & 73.93 & 74.88 & 75.07 & \videoBd{77.47} & \videoUd{76.64} \\
      UCF101 & 92.40 & 90.50 & 90.10 & 91.00 & \videoBd{91.40} & \videoUd{91.20} & 91.10 \\
      \textit{Overall}\,(8) & 68.72 & 67.58 & 67.04 & 67.69 & \videoUd{68.55} & 67.23 & \videoBd{69.31} \\
      \specialrule{\lightrulewidth}{\aboverulesep}{0pt}
      \multicolumn{8}{@{}c@{}}{\videoRate{blue!8}{Retain 15\% of visual tokens}} \\
      ActivityNetQA & 76.10 & \videoUd{76.50} & 76.40 & 75.50 & \videoBd{76.60} & 75.60 & \videoUd{76.50} \\
      Breakfast & 57.27 & 54.50 & 53.81 & 55.43 & \videoBd{57.74} & 43.88 & \videoUd{55.66} \\
      DiDeMo & 57.17 & 57.77 & 56.27 & 57.77 & 58.17 & \videoUd{61.75} & \videoBd{61.95} \\
      K700 & 62.30 & 62.20 & 63.10 & 62.60 & \videoUd{63.50} & 60.60 & \videoBd{64.10} \\
      MSR-VTT & 54.60 & 50.60 & 50.20 & 50.90 & \videoUd{52.50} & \videoBd{54.00} & \videoBd{54.00} \\
      MSVD & 73.88 & \videoUd{73.88} & 72.54 & 73.43 & \videoBd{74.33} & 72.99 & \videoBd{74.33} \\
      QVHighlight & 76.08 & 74.70 & 73.93 & 74.88 & 75.16 & \videoBd{77.19} & \videoUd{76.73} \\
      UCF101 & 92.40 & 90.50 & 90.10 & 91.00 & \videoBd{91.40} & \videoUd{91.20} & 91.10 \\
      \textit{Overall}\,(8) & 68.72 & 67.58 & 67.04 & 67.69 & \videoUd{68.67} & 67.15 & \videoBd{69.30} \\
      \specialrule{\lightrulewidth}{\aboverulesep}{0pt}
      \bottomrule
    \end{tabular}%
  }
\end{table}

\paragraph{Transfer to established embedding models.}
We further test generalization on GME-Qwen2-VL-2B~\cite{zhang2025gme} and VLM2Vec-V2~\cite{meng2025vlm2vecv2} using the same 24 tasks and four retention rates.
GME adapts Qwen2-VL for unified retrieval over text, images, and their combinations; VLM2Vec-V2 learns general-purpose embeddings for images, videos, and visual documents.
These established models have lower uncompressed Overall scores than the newer Qwen3-VL-Embedding and WeMM-Embedding models evaluated above.
Tables~\ref{tab:supp:gme-extension} and~\ref{tab:supp:vlm2vec-extension} show that DuaCE transfers to both models: its resize variants achieve the highest Overall scores at every retention rate.
The gains across these model families support the generality of joint pixel-space reduction and feature-space compression.

\begin{table*}[t]
\centering
\caption{\textbf{GME-Qwen2-VL-2B transfer results.} Notation and metrics follow Table~\ref{tab:supp:qwen8b-extension}.}
\label{tab:supp:gme-extension}
\begingroup
\fontsize{7}{8.4}\selectfont
\setlength{\tabcolsep}{1.5pt}
\renewcommand{\arraystretch}{1.07}
\newdimen\transferWidth
\transferWidth=\dimexpr(\textwidth-0.78in-26\tabcolsep-3\arrayrulewidth)/13\relax
\begin{tabular}{@{}p{0.78in}|>{\centering\arraybackslash}p{\transferWidth}|*{9}{>{\centering\arraybackslash}p{\transferWidth}}|*{2}{>{\columncolor{blue!3}\centering\arraybackslash}p{\transferWidth}}>{\columncolor{blue!3}[\tabcolsep][0pt]\centering\arraybackslash}p{\transferWidth}@{}}
\toprule
{\fontsize{6}{7.2}\selectfont Task} & \makebox[\transferWidth][c]{\fontsize{6}{7.2}\selectfont Dense} & \makebox[\transferWidth][c]{\fontsize{6}{7.2}\selectfont MMTok} & \makebox[\transferWidth][c]{\fontsize{6}{7.2}\selectfont FastV} & \makebox[\transferWidth][c]{\fontsize{6}{7.2}\selectfont DART} & \makebox[\transferWidth][c]{\fontsize{6}{7.2}\selectfont DivPrune} & \makebox[\transferWidth][c]{\fontsize{6}{7.2}\selectfont SIEVE} & \makebox[\transferWidth][c]{\fontsize{6}{7.2}\selectfont SparseVLM} & \makebox[\transferWidth][c]{\fontsize{6}{7.2}\selectfont SPARE} & \makebox[\transferWidth][c]{\fontsize{6}{7.2}\selectfont SVDPrune} & \makebox[\transferWidth][c]{\fontsize{6}{7.2}\selectfont PruneSID} & \makebox[\transferWidth][c]{\fontsize{6}{7.2}\selectfont DuaCE-N} & \makebox[\transferWidth][c]{\fontsize{6}{7.2}\selectfont DuaCE-R} & \makebox[\transferWidth][c]{\fontsize{6}{7.2}\selectfont DuaCE-A} \\
\specialrule{\lightrulewidth}{2pt}{0pt}
\rowcolor{red!8}\multicolumn{14}{c}{\rule[-2pt]{0pt}{11pt}\textbf{Retain 5\% of visual tokens}} \\
Image Cls.\,(5) & 49.34 & 32.88 & 30.28 & 36.38 & 37.28 & 24.76 & 34.00 & 31.52 & 25.90 & 38.80 & 39.90 & \textbf{44.36} & \underline{42.94} \\
Image Ret.\,(5) & 54.20 & 37.24 & 36.20 & 38.56 & 38.12 & 29.36 & 41.48 & 42.68 & 33.44 & 43.84 & 43.26 & \textbf{49.46} & \underline{48.70} \\
Image QA\,(5) & 41.96 & 28.90 & 30.26 & 31.34 & 32.44 & 31.32 & \textbf{38.46} & 23.78 & 21.82 & 28.72 & 31.16 & 34.92 & \underline{35.82} \\
Image Loc.\,(4) & 57.22 & 19.02 & 16.55 & 20.12 & 21.88 & 13.80 & 25.18 & 15.12 & 10.32 & 25.50 & 20.80 & \underline{35.42} & \textbf{40.28} \\
VisDoc\,(5) & 82.16 & 60.05 & 54.46 & \underline{66.73} & 66.60 & 55.23 & 51.82 & 27.83 & 19.44 & 56.84 & 55.68 & 65.63 & \textbf{68.60} \\
\textit{Overall}\,(24) & 56.97 & 36.31 & 34.26 & 39.40 & 39.99 & 31.61 & 38.73 & 28.73 & 22.68 & 39.29 & 38.88 & \underline{46.40} & \textbf{47.56} \\
\specialrule{\lightrulewidth}{2pt}{0pt}
\rowcolor{orange!10}\multicolumn{14}{c}{\rule[-2pt]{0pt}{11pt}\textbf{Retain 10\% of visual tokens}} \\
Image Cls.\,(5) & 49.34 & 35.14 & 41.26 & 41.68 & 42.10 & 37.00 & 39.80 & 39.76 & 35.00 & 43.46 & 43.86 & \textbf{47.30} & \underline{46.40} \\
Image Ret.\,(5) & 54.20 & 45.26 & 45.54 & 48.32 & 47.76 & 45.90 & 47.96 & 49.28 & 45.54 & 50.96 & 49.10 & \textbf{52.02} & \underline{51.46} \\
Image QA\,(5) & 41.96 & 33.68 & 36.68 & 35.76 & 36.38 & \underline{39.00} & \textbf{41.04} & 30.22 & 29.30 & 30.70 & 34.18 & 37.82 & 37.80 \\
Image Loc.\,(4) & 57.22 & 26.45 & 29.10 & 32.38 & 33.92 & 35.50 & 38.82 & 28.40 & 24.95 & 35.80 & 30.38 & \underline{48.15} & \textbf{48.38} \\
VisDoc\,(5) & 82.16 & 69.87 & 66.38 & \underline{74.17} & \textbf{74.56} & 73.21 & 66.58 & 50.83 & 42.00 & 61.07 & 70.63 & 73.24 & 74.05 \\
\textit{Overall}\,(24) & 56.97 & 42.73 & 44.40 & 47.05 & 47.49 & 46.56 & 47.17 & 40.17 & 35.79 & 44.76 & 46.26 & \textbf{51.85} & \underline{51.75} \\
\specialrule{\lightrulewidth}{2pt}{0pt}
\rowcolor{green!8}\multicolumn{14}{c}{\rule[-2pt]{0pt}{11pt}\textbf{Retain 12.5\% of visual tokens}} \\
Image Cls.\,(5) & 49.34 & 36.40 & 44.06 & 43.90 & 44.42 & 42.02 & 42.18 & 42.92 & 38.26 & 44.16 & 44.44 & \textbf{47.80} & \underline{47.78} \\
Image Ret.\,(5) & 54.20 & 47.38 & 48.66 & 51.64 & 51.76 & 50.64 & 50.50 & 51.98 & 48.62 & 50.86 & 51.88 & \underline{52.90} & \textbf{53.40} \\
Image QA\,(5) & 41.96 & 35.54 & 38.38 & 36.66 & 37.56 & \underline{40.24} & \textbf{41.86} & 32.16 & 31.90 & 31.84 & 35.66 & 38.66 & 38.68 \\
Image Loc.\,(4) & 57.22 & 29.02 & 35.55 & 39.90 & 40.62 & 42.30 & 43.98 & 33.70 & 31.12 & 37.50 & 35.00 & \textbf{52.05} & \underline{49.65} \\
VisDoc\,(5) & 82.16 & 71.75 & 69.53 & \textbf{76.61} & \underline{75.41} & 74.74 & 71.09 & 55.40 & 49.44 & 62.90 & 72.57 & 75.07 & 75.07 \\
\textit{Overall}\,(24) & 56.97 & 44.64 & 47.72 & 50.15 & 50.34 & 50.31 & 50.17 & 43.63 & 40.23 & 45.78 & 48.45 & \textbf{53.35} & \underline{53.05} \\
\specialrule{\lightrulewidth}{2pt}{0pt}
\rowcolor{blue!8}\multicolumn{14}{c}{\rule[-2pt]{0pt}{11pt}\textbf{Retain 15\% of visual tokens}} \\
Image Cls.\,(5) & 49.34 & 37.34 & 45.20 & 44.58 & 44.86 & 43.88 & 42.96 & 44.10 & 39.76 & 44.74 & 45.46 & \textbf{48.24} & \underline{48.02} \\
Image Ret.\,(5) & 54.20 & 48.48 & 49.42 & 52.60 & 52.42 & 51.94 & 51.28 & 52.10 & 48.60 & 50.70 & 52.60 & \underline{53.10} & \textbf{54.76} \\
Image QA\,(5) & 41.96 & 36.74 & 39.26 & 37.34 & 37.88 & \underline{40.66} & \textbf{41.74} & 33.42 & 32.78 & 32.84 & 36.38 & 38.88 & 38.98 \\
Image Loc.\,(4) & 57.22 & 31.98 & 39.68 & 43.28 & 44.02 & 46.00 & 46.80 & 38.02 & 34.35 & 38.90 & 39.08 & \textbf{54.75} & \underline{52.98} \\
VisDoc\,(5) & 82.16 & 73.94 & 72.24 & \textbf{77.26} & 77.08 & 76.94 & 72.46 & 59.18 & 54.67 & 63.92 & 74.04 & 74.84 & \underline{77.12} \\
\textit{Overall}\,(24) & 56.97 & 46.27 & 49.55 & 51.33 & 51.56 & 52.13 & 51.23 & 45.67 & 42.35 & 46.53 & 49.95 & \underline{53.93} & \textbf{54.43} \\
\bottomrule
\end{tabular}
\endgroup
\end{table*}

\begin{table*}[t]
\centering
\caption{\textbf{VLM2Vec-V2 transfer results.} Notation and metrics follow Table~\ref{tab:supp:qwen8b-extension}.}
\label{tab:supp:vlm2vec-extension}
\begingroup
\fontsize{7}{8.4}\selectfont
\setlength{\tabcolsep}{1.5pt}
\renewcommand{\arraystretch}{1.07}
\newdimen\transferWidth
\transferWidth=\dimexpr(\textwidth-0.78in-26\tabcolsep-3\arrayrulewidth)/13\relax
\begin{tabular}{@{}p{0.78in}|>{\centering\arraybackslash}p{\transferWidth}|*{9}{>{\centering\arraybackslash}p{\transferWidth}}|*{2}{>{\columncolor{blue!3}\centering\arraybackslash}p{\transferWidth}}>{\columncolor{blue!3}[\tabcolsep][0pt]\centering\arraybackslash}p{\transferWidth}@{}}
\toprule
{\fontsize{6}{7.2}\selectfont Task} & \makebox[\transferWidth][c]{\fontsize{6}{7.2}\selectfont Dense} & \makebox[\transferWidth][c]{\fontsize{6}{7.2}\selectfont MMTok} & \makebox[\transferWidth][c]{\fontsize{6}{7.2}\selectfont FastV} & \makebox[\transferWidth][c]{\fontsize{6}{7.2}\selectfont DART} & \makebox[\transferWidth][c]{\fontsize{6}{7.2}\selectfont DivPrune} & \makebox[\transferWidth][c]{\fontsize{6}{7.2}\selectfont SIEVE} & \makebox[\transferWidth][c]{\fontsize{6}{7.2}\selectfont SparseVLM} & \makebox[\transferWidth][c]{\fontsize{6}{7.2}\selectfont SPARE} & \makebox[\transferWidth][c]{\fontsize{6}{7.2}\selectfont SVDPrune} & \makebox[\transferWidth][c]{\fontsize{6}{7.2}\selectfont PruneSID} & \makebox[\transferWidth][c]{\fontsize{6}{7.2}\selectfont DuaCE-N} & \makebox[\transferWidth][c]{\fontsize{6}{7.2}\selectfont DuaCE-R} & \makebox[\transferWidth][c]{\fontsize{6}{7.2}\selectfont DuaCE-A} \\
\specialrule{\lightrulewidth}{2pt}{0pt}
\rowcolor{red!8}\multicolumn{14}{c}{\rule[-2pt]{0pt}{11pt}\textbf{Retain 5\% of visual tokens}} \\
Image Cls.\,(5) & 49.86 & 28.98 & 27.22 & 29.40 & 34.94 & 24.52 & 24.46 & 27.54 & 25.16 & 33.68 & 33.68 & \underline{39.22} & \textbf{40.06} \\
Image Ret.\,(5) & 54.10 & 23.48 & 32.20 & 28.34 & 26.24 & 25.24 & 22.88 & 30.60 & 28.78 & 28.48 & 35.46 & \textbf{43.56} & \underline{40.84} \\
Image QA\,(5) & 56.38 & 38.50 & 38.70 & 42.42 & \underline{44.92} & 40.46 & 42.84 & 37.88 & 32.56 & 39.46 & 41.80 & 44.44 & \textbf{45.66} \\
Image Loc.\,(4) & 73.90 & 15.40 & 20.72 & 19.98 & 20.28 & 18.80 & 13.60 & 20.32 & 14.45 & 25.12 & \underline{33.40} & \textbf{41.00} & 32.92 \\
VisDoc\,(5) & 74.98 & 30.63 & 61.83 & 58.39 & 59.58 & \underline{64.83} & 37.81 & 43.16 & 36.22 & 42.62 & 50.77 & 58.72 & \textbf{67.11} \\
\textit{Overall}\,(24) & 61.34 & 27.90 & 36.78 & 36.36 & 37.90 & 35.43 & 28.93 & 32.38 & 27.97 & 34.24 & 39.26 & \underline{45.57} & \textbf{45.83} \\
\specialrule{\lightrulewidth}{2pt}{0pt}
\rowcolor{orange!10}\multicolumn{14}{c}{\rule[-2pt]{0pt}{11pt}\textbf{Retain 10\% of visual tokens}} \\
Image Cls.\,(5) & 49.86 & 31.92 & 37.42 & 40.66 & 40.52 & 33.54 & 30.52 & 37.16 & 32.48 & 38.76 & 42.70 & \textbf{44.88} & \underline{43.46} \\
Image Ret.\,(5) & 54.10 & 29.36 & 41.18 & 41.16 & 34.56 & 36.76 & 34.46 & 43.50 & 37.86 & 37.70 & 43.58 & \textbf{47.58} & \underline{45.28} \\
Image QA\,(5) & 56.38 & 45.14 & 47.84 & 49.02 & \underline{50.76} & 49.88 & \textbf{51.36} & 46.98 & 45.04 & 45.70 & 48.12 & 50.32 & 48.56 \\
Image Loc.\,(4) & 73.90 & 22.78 & 35.95 & 31.12 & 30.45 & 33.45 & 29.35 & 36.75 & 29.95 & 33.35 & \underline{44.60} & \textbf{46.98} & 43.92 \\
VisDoc\,(5) & 74.98 & 32.80 & 68.32 & 66.78 & 66.65 & \textbf{71.13} & 53.47 & 55.32 & 51.32 & 54.49 & 62.94 & 66.02 & \underline{71.09} \\
\textit{Overall}\,(24) & 61.34 & 32.80 & 46.57 & 46.36 & 45.18 & 45.43 & 40.27 & 44.24 & 39.72 & 42.36 & 48.55 & \textbf{51.33} & \underline{50.73} \\
\specialrule{\lightrulewidth}{2pt}{0pt}
\rowcolor{green!8}\multicolumn{14}{c}{\rule[-2pt]{0pt}{11pt}\textbf{Retain 12.5\% of visual tokens}} \\
Image Cls.\,(5) & 49.86 & 32.08 & 39.88 & 41.88 & 41.44 & 36.06 & 33.04 & 38.52 & 33.88 & 38.96 & 42.92 & \textbf{45.32} & \underline{44.36} \\
Image Ret.\,(5) & 54.10 & 30.32 & 42.46 & 42.50 & 35.54 & 38.34 & 35.94 & 44.62 & 38.70 & 37.70 & \underline{46.44} & \textbf{48.02} & 45.42 \\
Image QA\,(5) & 56.38 & 46.70 & 49.42 & 50.02 & \underline{51.38} & 51.00 & \textbf{52.60} & 48.10 & 46.76 & 45.42 & 49.86 & 50.80 & 51.36 \\
Image Loc.\,(4) & 73.90 & 25.78 & 38.40 & 35.42 & 33.32 & 35.92 & 34.12 & 39.95 & 33.35 & 35.52 & \underline{48.18} & \textbf{48.32} & 45.52 \\
VisDoc\,(5) & 74.98 & 33.06 & 69.96 & 69.09 & 68.95 & \textbf{72.88} & 59.19 & 59.11 & 56.88 & 59.15 & 62.78 & 69.03 & \underline{72.01} \\
\textit{Overall}\,(24) & 61.34 & 33.91 & 48.43 & 48.30 & 46.66 & 47.30 & 43.35 & 46.31 & 42.27 & 43.68 & 50.11 & \textbf{52.46} & \underline{51.99} \\
\specialrule{\lightrulewidth}{2pt}{0pt}
\rowcolor{blue!8}\multicolumn{14}{c}{\rule[-2pt]{0pt}{11pt}\textbf{Retain 15\% of visual tokens}} \\
Image Cls.\,(5) & 49.86 & 33.60 & 41.92 & 42.70 & 42.30 & 38.78 & 35.52 & 40.54 & 35.60 & 39.34 & 44.32 & \textbf{45.58} & \underline{44.70} \\
Image Ret.\,(5) & 54.10 & 30.64 & 43.78 & 43.18 & 36.22 & 39.26 & 37.32 & 45.10 & 40.50 & 38.74 & 46.50 & \textbf{48.12} & \underline{46.62} \\
Image QA\,(5) & 56.38 & 48.22 & 51.40 & 51.76 & 52.46 & \underline{52.48} & \textbf{53.58} & 49.66 & 48.18 & 46.60 & 50.62 & 51.78 & 51.36 \\
Image Loc.\,(4) & 73.90 & 30.22 & 45.12 & 42.40 & 39.18 & 42.05 & 40.82 & 45.92 & 39.05 & 38.12 & \textbf{53.90} & \underline{52.12} & 50.28 \\
VisDoc\,(5) & 74.98 & 36.69 & 70.78 & 70.96 & 70.10 & \textbf{73.37} & 61.56 & 60.41 & 59.97 & 57.68 & 66.47 & 71.67 & \underline{72.87} \\
\textit{Overall}\,(24) & 61.34 & 36.11 & 50.83 & 50.53 & 48.42 & 49.48 & 45.97 & 48.43 & 44.89 & 44.35 & 52.30 & \textbf{53.93} & \underline{53.29} \\
\bottomrule
\end{tabular}
\endgroup
\end{table*}

\subsection{Asymmetric Query and Corpus Compression}
Following the analysis of textual guidance in the main paper,
we distinguish content-specific guidance from generic prompts by the information they provide
about each input, which depend on the relative richness of the accompanying text, rather than a fixed assignment to the query or corpus. We test this distinction by comparing query-only, corpus-only, and both-side visual compression.

We study asymmetric compression on CIRR, FashionIQ, and OVEN with the same four final visual-token retention rates. CIRR and FashionIQ combine a reference image with a detailed modification instruction, so the query carries the richer textual signal. OVEN pairs an image and question with a corpus entry containing an entity image and a detailed textual description, so the corpus carries the richer textual signal. Query-only compression retains higher scores than corpus-only compression on CIRR and FashionIQ, while the ordering reverses on OVEN. Averaged over the four rates, compressing only the text-rich side has an advantage of 8.13 points on CIRR, 4.18 points on FashionIQ, and 11.33 points on OVEN. Compressing both sides produces the lowest score in each task, consistent with information loss across both embedding branches.

\begin{figure*}[t]
  \centering
  \begin{subfigure}{\textwidth}
    \centering
    \includegraphics[width=\textwidth]{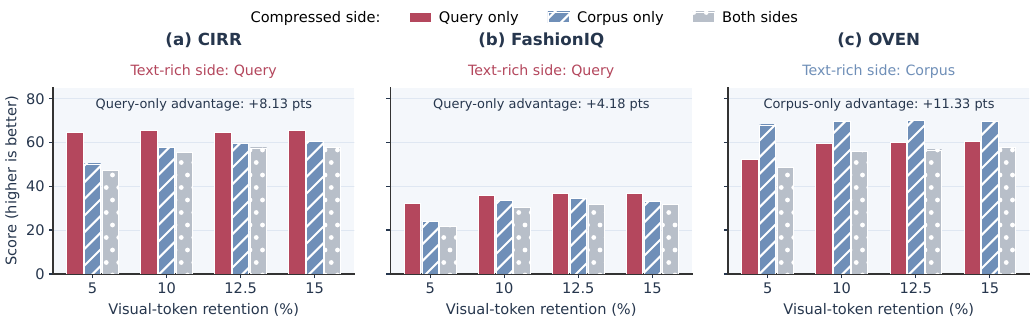}
    \caption{Asymmetric compression scores across query and corpus sides.}
    \label{fig:supp:side-compression}
  \end{subfigure}
  \vspace{2pt}
  \begin{subfigure}{\textwidth}
    \centering
    \includegraphics[width=\textwidth]{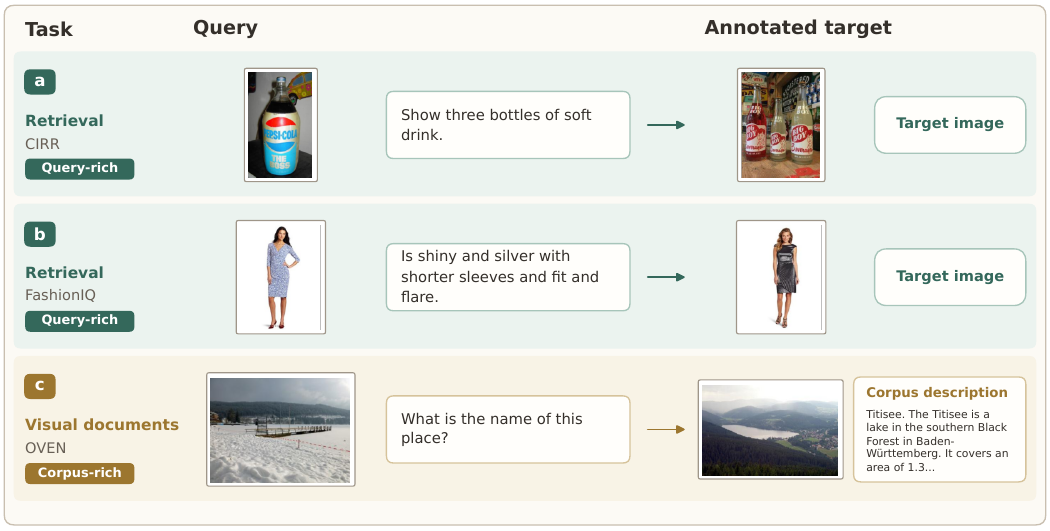}
    \caption{Query and corpus structures in the three tasks.}
    \label{fig:supp:side-task-examples}
  \end{subfigure}
  \caption{\textbf{Asymmetric visual compression and task-side evidence.}
  (a) CIRR and FashionIQ contain rich query instructions, whereas OVEN provides detailed textual descriptions in the corpus. Bars show Recall@1 for query-only, corpus-only, and both-side compression at four final visual-token retention rates. (b) The three task examples use the first A100 evaluation record from each task, with the text-rich side marked above each row.}
  \label{fig:supp:asymmetric-compression}
\end{figure*}

Figure~\ref{fig:supp:side-compression} quantifies this reversal, and the examples in Fig.~\ref{fig:supp:side-task-examples} illustrate its source: detailed modification instructions enrich the query on CIRR and FashionIQ, whereas entity descriptions enrich the corpus on OVEN. The compression preference follows textual information richness across the two sides. The side with richer textual support tolerates stronger visual compression, which supports allocating visual budgets according to the available guidance instead of the query or corpus label.

\subsection{Cost of Reading Attention Weights}
Attention-based pruning methods such as FastV and SparseVLM require explicit LM attention maps to score visual tokens.
FlashAttention-2 (FA2) computes attention through a fused kernel without returning the full attention matrix, so these selectors use eager attention to access the required weights.
This change also interrupts packed variable-length batching in our implementations: sequences must be padded to a common length, and the LM processes additional padding tokens.
Even a single layer that reads attention weights requires this transition applied to all the layers
from the packed execution path.
The cost therefore includes attention-map computation and token selection, as well as the loss of fused attention and packed batching.

To separate these costs, the Prefix control in Table~\ref{tab:supp:attention-latency} truncates each visual sequence to its first $K$ tokens before the LM, where $K$ matches the final retained count of the pruning methods.
The two Prefix rows retain identical tokens and differ in their LM execution path.
Switching from padded eager attention to packed FA2 reduces LM latency from 47.1 to 34.2 ms per page, a 27.3\% reduction, while full encoding falls from 299.2 to 286.2 ms.
FastV and SparseVLM require 87.8 and 161.9 ms in the LM, respectively, despite the same target retention of 12.5\%.
These times are 2.6 and 4.7 times the packed Prefix latency; full encoding rises to 341.3 and 414.3 ms.
The gap includes attention-based selection, processing before pruning, and the less efficient execution path.
Thus, reducing the final visual-token count alone does not deliver the speedup of direct truncation: the added overhead consumes much of the computational benefit of pruning.

\begin{table}[tb]
  \centering
  \caption{\textbf{ArxivQA latency (ms/page).} Qwen3-8B encodes 16 pages in batches of eight on a shared A100 at 12.5\% target retention. All rows use FA2 in the vision encoder. The two prefix controls retain identical tokens on each page.}
  \label{tab:supp:attention-latency}
  \footnotesize
  \begin{tabular*}{\columnwidth}{@{\extracolsep{\fill}}llrr@{}}
    \toprule
    Method & LM backend & LM & Full encoding \\
    \midrule
    FastV     & Eager & 87.8 & 341.3 \\
    SparseVLM & Eager & 161.9 & 414.3 \\
    \midrule
    Prefix & Eager (padded) & 47.1 & 299.2 \\
    Prefix & FA2 (packed)   & 34.2 & 286.2 \\
    \multicolumn{2}{@{}l}{Prefix latency reduction with FA2} & 27.3\% & 4.4\% \\
    \bottomrule
  \end{tabular*}
\end{table}

\section{Additional Methods and Their Variants}
\label{sec:supp:recent-methods}

Recent VLM pruning methods use several signals to identify visual redundancy.
CLS-based methods such as VisionZip and VisPruner propose mean attention as a substitute for backbones without a CLS token, while other approaches emphasize spatial selection and merging, spectral structure, or cross-modal interactions.
Table~\ref{tab:supp:recent-methods} compares how these designs transfer to Qwen3-VL-Embedding-2B on the same 24 full tasks.
This transfer reveals that simpler proxies can outperform implementations that preserve the original scoring rules and pruning locations.
Table~\ref{tab:supp:method-adaptations} examines this finding through a comparison of merger-level adaptations, denoted by M, with the paper reproductions.

\newlength{\recentMethodWidth}
\begin{table*}[t]
\centering
\caption{\textbf{Additional pruning methods on Qwen3-VL-Embedding-2B.}
Image groups report Recall@1 and VisDoc reports nDCG@5, both scaled by 100.
Overall is the 24-task mean. Bold and underlined values denote the best and second-best compressed results.
VisionZip, VisPruner, and SCoRe use row-mean visual attention in place of CLS attention.
PruMerge+ uses the fixed-budget Qwen adaptation described in Section~\ref{sec:supp:recent-methods}.
All baselines use native resolution; DuaCE-N/R/A use native, quarter-area, and adaptive inputs.}
\label{tab:supp:recent-methods}
\begingroup
\fontsize{7}{8.4}\selectfont
\setlength{\tabcolsep}{2pt}
\renewcommand{\arraystretch}{1.07}
\setlength{\recentMethodWidth}{\dimexpr(\textwidth-0.78in-26\tabcolsep-3\arrayrulewidth)/13\relax}
\begin{tabular}{@{}p{0.78in}|>{\centering\arraybackslash}p{\recentMethodWidth}|*{9}{>{\centering\arraybackslash}p{\recentMethodWidth}}|*{2}{>{\columncolor{blue!3}\centering\arraybackslash}p{\recentMethodWidth}}>{\columncolor{blue!3}[\tabcolsep][0pt]\centering\arraybackslash}p{\recentMethodWidth}@{}}
\toprule
{\fontsize{6.5}{7.8}\selectfont Task} & \makebox[\recentMethodWidth][c]{\fontsize{6.5}{7.8}\selectfont Dense} & \makebox[\recentMethodWidth][c]{\fontsize{6.5}{7.8}\selectfont N\"uwa} & \makebox[\recentMethodWidth][c]{\fontsize{6.5}{7.8}\selectfont VisionZip} & \makebox[\recentMethodWidth][c]{\fontsize{6.5}{7.8}\selectfont VisPruner} & \makebox[\recentMethodWidth][c]{\fontsize{6.5}{7.8}\selectfont VLM-Pruner} & \makebox[\recentMethodWidth][c]{\fontsize{6.5}{7.8}\selectfont EADP-K} & \makebox[\recentMethodWidth][c]{\fontsize{6.5}{7.8}\selectfont SCoRe} & \makebox[\recentMethodWidth][c]{\fontsize{6.5}{7.8}\selectfont MMTok} & \makebox[\recentMethodWidth][c]{\fontsize{6.5}{7.8}\selectfont PruMerge+} & \makebox[\recentMethodWidth][c]{\fontsize{6.5}{7.8}\selectfont HiPrune} & \makebox[\recentMethodWidth][c]{\fontsize{6.5}{7.8}\selectfont DuaCE-N} & \makebox[\recentMethodWidth][c]{\fontsize{6.5}{7.8}\selectfont DuaCE-R} & \makebox[\recentMethodWidth][c]{\fontsize{6.5}{7.8}\selectfont DuaCE-A} \\
\specialrule{\lightrulewidth}{2pt}{0pt}
\rowcolor{red!8}\multicolumn{14}{c}{\rule[-2pt]{0pt}{11pt}\textbf{Retain 5\% of visual tokens}} \\
Image Cls.\,(5) & 59.26 & 47.84 & 44.70 & 44.04 & \underline{52.60} & 39.82 & 47.42 & 43.88 & 46.08 & 42.84 & 51.50 & 52.38 & \textbf{54.04} \\
Image Ret.\,(5) & 68.48 & 49.85 & 45.83 & 43.48 & 54.95 & 41.46 & 46.90 & 45.91 & 50.91 & 42.45 & 58.31 & \textbf{59.70} & \underline{59.09} \\
Image QA\,(5) & 74.40 & 55.58 & 51.24 & 53.62 & 62.68 & 52.22 & 57.50 & 60.18 & 54.22 & 48.72 & 62.76 & \underline{64.40} & \textbf{64.86} \\
Image Loc.\,(4) & 91.33 & 52.58 & 46.23 & 42.47 & 64.05 & 52.29 & 42.63 & 42.79 & 63.25 & 35.05 & \underline{76.03} & \textbf{76.12} & 74.07 \\
VisDoc\,(5) & 80.86 & 45.14 & 40.37 & 51.31 & 68.07 & 50.09 & 63.17 & 64.06 & 51.47 & 39.36 & 65.05 & \underline{68.08} & \textbf{73.36} \\
\textit{Overall}\,(24) & 74.18 & 50.10 & 45.65 & 47.17 & 60.32 & 46.96 & 51.89 & 51.72 & 52.77 & 41.96 & 62.18 & \underline{63.64} & \textbf{64.71} \\
\specialrule{\lightrulewidth}{2pt}{0pt}
\rowcolor{orange!10}\multicolumn{14}{c}{\rule[-2pt]{0pt}{11pt}\textbf{Retain 10\% of visual tokens}} \\
Image Cls.\,(5) & 59.26 & 53.52 & 50.44 & 51.04 & \underline{55.70} & 48.26 & 53.66 & 50.72 & 50.52 & 49.20 & 54.68 & 54.86 & \textbf{56.06} \\
Image Ret.\,(5) & 68.48 & 57.89 & 54.82 & 54.24 & 61.17 & 56.29 & 57.57 & 56.87 & 57.75 & 52.31 & 61.79 & \textbf{64.13} & \underline{63.76} \\
Image QA\,(5) & 74.40 & 65.64 & 58.14 & 60.46 & 67.14 & 62.44 & 66.06 & 66.88 & 61.60 & 56.68 & 68.30 & \underline{68.84} & \textbf{70.20} \\
Image Loc.\,(4) & 91.33 & 68.29 & 61.21 & 56.89 & 75.09 & 69.83 & 58.77 & 61.64 & 71.82 & 50.95 & \textbf{81.89} & 80.63 & \underline{81.01} \\
VisDoc\,(5) & 80.86 & 68.03 & 57.35 & 65.94 & 75.07 & 67.13 & 74.72 & 72.69 & 66.19 & 56.96 & 74.78 & \underline{75.77} & \textbf{78.61} \\
\textit{Overall}\,(24) & 74.18 & 62.44 & 56.19 & 57.75 & 66.49 & 60.41 & 62.30 & 61.77 & 61.15 & 53.31 & 67.72 & \underline{68.36} & \textbf{69.47} \\
\specialrule{\lightrulewidth}{2pt}{0pt}
\rowcolor{green!8}\multicolumn{14}{c}{\rule[-2pt]{0pt}{11pt}\textbf{Retain 12.5\% of visual tokens}} \\
Image Cls.\,(5) & 59.26 & 55.40 & 51.58 & 52.52 & \underline{56.84} & 50.24 & 54.78 & 52.78 & 52.88 & 51.14 & 55.46 & 55.68 & \textbf{57.66} \\
Image Ret.\,(5) & 68.48 & 59.62 & 56.49 & 55.59 & 62.21 & 58.95 & 59.20 & 58.28 & 58.81 & 54.34 & 63.01 & \textbf{64.67} & \underline{64.51} \\
Image QA\,(5) & 74.40 & 68.52 & 60.22 & 62.06 & 68.38 & 65.52 & 67.80 & 68.40 & 63.06 & 59.00 & \underline{69.78} & 69.14 & \textbf{71.30} \\
Image Loc.\,(4) & 91.33 & 72.02 & 64.34 & 60.93 & 78.15 & 72.52 & 62.79 & 64.70 & 74.28 & 55.08 & \textbf{83.66} & 81.78 & \underline{82.27} \\
VisDoc\,(5) & 80.86 & 71.64 & 62.37 & 69.31 & 76.01 & 71.60 & 77.16 & 74.21 & 69.98 & 62.08 & 76.47 & \underline{78.23} & \textbf{79.41} \\
\textit{Overall}\,(24) & 74.18 & 65.17 & 58.78 & 60.05 & 67.91 & 63.40 & 64.41 & 63.63 & 63.37 & 56.38 & 69.09 & \underline{69.40} & \textbf{70.56} \\
\specialrule{\lightrulewidth}{2pt}{0pt}
\rowcolor{blue!8}\multicolumn{14}{c}{\rule[-2pt]{0pt}{11pt}\textbf{Retain 15\% of visual tokens}} \\
Image Cls.\,(5) & 59.26 & \underline{57.14} & 52.26 & 53.04 & 56.98 & 51.20 & 55.86 & 53.32 & 53.14 & 52.06 & 56.24 & 56.16 & \textbf{58.08} \\
Image Ret.\,(5) & 68.48 & 60.37 & 56.98 & 55.86 & 62.71 & 60.13 & 60.57 & 59.19 & 59.70 & 55.24 & 63.71 & \underline{64.83} & \textbf{64.86} \\
Image QA\,(5) & 74.40 & 70.18 & 62.76 & 64.26 & 69.08 & 67.00 & 68.82 & 68.90 & 64.68 & 61.20 & \underline{70.78} & 70.14 & \textbf{71.54} \\
Image Loc.\,(4) & 91.33 & 78.24 & 70.56 & 67.39 & 82.01 & 79.22 & 70.46 & 71.98 & 77.44 & 60.95 & \textbf{85.69} & 83.17 & \underline{84.62} \\
VisDoc\,(5) & 80.86 & 74.27 & 67.59 & 69.45 & 76.59 & 73.67 & 77.91 & 74.54 & 71.78 & 66.55 & 77.60 & \underline{78.66} & \textbf{79.59} \\
\textit{Overall}\,(24) & 74.18 & 67.62 & 61.67 & 61.78 & 68.95 & 65.70 & 66.57 & 65.32 & 64.85 & 59.13 & \underline{70.18} & 70.07 & \textbf{71.20} \\
\bottomrule
\end{tabular}
\endgroup
\end{table*}

\paragraph{Transferring visual-attention salience.}
VisionZip~\cite{visionzip} and VisPruner~\cite{vispruner} explicitly support encoders without a CLS token by averaging the attention each patch receives over visual queries and heads.
We follow this prescription for Qwen3 and use the same replacement signal for SCoRe~\cite{score}.
This average gives every visual query equal weight, whereas CLS attention uses a dedicated global query.
The two readouts can therefore rank patches differently, and high incoming attention need not imply a large contribution to the final retrieval embedding.
At 5\% retention, VisionZip and VisPruner reach Overall scores of 45.65 and 47.17, compared with 62.18 for DuaCE-N.
Their localization scores are only 46.23 and 42.47.
Thus, the published no-CLS prescription enables execution on Qwen3 but does not preserve strong retrieval accuracy at small budgets.

The selection rule also matters: SCoRe combines salience with farthest-point coverage and outperforms both methods in Overall at every budget.
The advantage is pronounced on VisDoc: at 12.5\% retention, SCoRe exceeds VisionZip and VisPruner by 14.79 and 7.85 points, respectively.
HiPrune~\cite{hiprune} instead uses intermediate- and final-layer visual attention to select object anchors, their neighbors, and global tokens, yet its localization score falls to 35.05 at 5\% retention.
These differences indicate that attention salience alone does not explain transfer performance; coverage and the treatment of discarded features also matter.

\paragraph{Spatial selection and merging.}
PruMerge+~\cite{prumerge} merges features around salient and spatially distributed centers.
Our fixed-budget adaptation replaces CLS attention with final-block mean incoming attention and counts one summary of dropped features inside the output budget.
It exceeds HiPrune in every task group at all four budgets; its 5\% localization score is 63.25.
VLM-Pruner~\cite{vlmpruner} combines spatially buffered selection with weighted merging before LM layer 2, while N\"uwa~\cite{nuwa} combines spatial aggregation before layer 0 with further pruning before layer 15.
VLM-Pruner has the highest Overall score among the additional baselines at every budget and exceeds DuaCE-N on VisDoc at 5\% and 10\% retention.
N\"uwa becomes more competitive as the budget increases and surpasses VLM-Pruner on classification and QA at 15\%.
DuaCE-N leads VLM-Pruner in Overall by 1.18--1.86 points across the four budgets.

\paragraph{Spectral and multimodal selection.}
EADP-K uses E-AdaPrune's spectral-energy and leverage criterion~\cite{eadaprune} with a fixed final token budget.
MMTok~\cite{mmtok} instead combines pre-merger visual coverage with post-merger text relevance.
At 10\% retention, EADP-K exceeds MMTok on localization by 8.19 points,
but trails it on QA and VisDoc by 4.44 and 5.56 points.
Spectral importance and multimodal coverage therefore favor different task groups; preserving high-energy feature directions does not consistently preserve the evidence needed for question answering and document retrieval.

\newlength{\adaptationScoreWidth}
\begin{table}[t]
\centering
\caption{\textbf{Paper reproductions and merger adaptations.}
Qwen3-VL-Embedding-2B uses native inputs and matched final token budgets.
Each pair compares the paper reproduction (Paper) with the merger adaptation (M); bold marks the higher score within each pair.
Metrics and aggregation follow Table~\ref{tab:supp:recent-methods}.}
\label{tab:supp:method-adaptations}
\begingroup
\fontsize{7.2}{8.6}\selectfont
\setlength{\tabcolsep}{2.2pt}
\setlength{\adaptationScoreWidth}{\dimexpr(\columnwidth-0.83in-12\tabcolsep-3\arrayrulewidth)/6\relax}
\renewcommand{\arraystretch}{1.10}
\begin{tabular}{@{}p{0.83in}|*{2}{>{\centering\arraybackslash}p{\adaptationScoreWidth}>{\columncolor{blue!3}\centering\arraybackslash}p{\adaptationScoreWidth}|}>{\centering\arraybackslash}p{\adaptationScoreWidth}>{\columncolor{blue!3}[\tabcolsep][0pt]\centering\arraybackslash}p{\adaptationScoreWidth}@{}}
\toprule
\multirow{2}{*}{\textbf{Task}} & \multicolumn{2}{c|}{\textbf{SCoRe}} & \multicolumn{2}{c|}{\textbf{N\"uwa}} & \multicolumn{2}{c}{\textbf{MMTok}} \\
 & Paper & M & Paper & M & Paper & M \\
\specialrule{\lightrulewidth}{2pt}{0pt}
\rowcolor{red!8}\multicolumn{7}{c}{\rule[-2pt]{0pt}{11pt}\textbf{Retain 5\% of visual tokens}} \\
Image Cls.\,(5) & \textbf{47.42} & 44.56 & \textbf{47.84} & 46.06 & 43.88 & \textbf{46.22} \\
Image Ret.\,(5) & 46.90 & \textbf{52.62} & 49.85 & \textbf{56.06} & 45.91 & \textbf{47.89} \\
Image QA\,(5) & \textbf{57.50} & 52.74 & \textbf{55.58} & \textbf{55.58} & 60.18 & \textbf{62.42} \\
Image Loc.\,(4) & 42.63 & \textbf{57.77} & 52.58 & \textbf{73.68} & 42.79 & \textbf{42.80} \\
VisDoc\,(5) & \textbf{63.17} & 55.15 & \textbf{45.14} & 44.86 & 64.06 & \textbf{71.76} \\
\textit{Overall}\,(24) & 51.89 & \textbf{52.35} & 50.10 & \textbf{54.48} & 51.72 & \textbf{54.69} \\
\specialrule{\lightrulewidth}{2pt}{0pt}
\rowcolor{orange!10}\multicolumn{7}{c}{\rule[-2pt]{0pt}{11pt}\textbf{Retain 10\% of visual tokens}} \\
Image Cls.\,(5) & \textbf{53.66} & 48.04 & \textbf{53.52} & 50.60 & 50.72 & \textbf{53.98} \\
Image Ret.\,(5) & 57.57 & \textbf{58.63} & 57.89 & \textbf{60.51} & 56.87 & \textbf{59.93} \\
Image QA\,(5) & \textbf{66.06} & 58.58 & \textbf{65.64} & 63.00 & 66.88 & \textbf{69.28} \\
Image Loc.\,(4) & 58.77 & \textbf{70.17} & 68.29 & \textbf{80.11} & 61.64 & \textbf{63.04} \\
VisDoc\,(5) & \textbf{74.72} & 64.66 & \textbf{68.03} & 65.06 & 72.69 & \textbf{76.64} \\
\textit{Overall}\,(24) & \textbf{62.30} & 59.59 & 62.44 & \textbf{63.18} & 61.77 & \textbf{64.64} \\
\specialrule{\lightrulewidth}{2pt}{0pt}
\rowcolor{green!8}\multicolumn{7}{c}{\rule[-2pt]{0pt}{11pt}\textbf{Retain 12.5\% of visual tokens}} \\
Image Cls.\,(5) & \textbf{54.78} & 49.84 & \textbf{55.40} & 52.28 & 52.78 & \textbf{55.30} \\
Image Ret.\,(5) & 59.20 & \textbf{59.49} & 59.62 & \textbf{61.89} & 58.28 & \textbf{61.60} \\
Image QA\,(5) & \textbf{67.80} & 59.90 & \textbf{68.52} & 65.26 & 68.40 & \textbf{70.18} \\
Image Loc.\,(4) & 62.79 & \textbf{72.45} & 72.02 & \textbf{81.47} & 64.70 & \textbf{66.03} \\
VisDoc\,(5) & \textbf{77.16} & 67.26 & \textbf{71.64} & 70.14 & 74.21 & \textbf{77.80} \\
\textit{Overall}\,(24) & \textbf{64.41} & 61.34 & 65.17 & \textbf{65.57} & 63.63 & \textbf{66.19} \\
\specialrule{\lightrulewidth}{2pt}{0pt}
\rowcolor{blue!8}\multicolumn{7}{c}{\rule[-2pt]{0pt}{11pt}\textbf{Retain 15\% of visual tokens}} \\
Image Cls.\,(5) & \textbf{55.86} & 50.16 & \textbf{57.14} & 52.74 & 53.32 & \textbf{55.42} \\
Image Ret.\,(5) & \textbf{60.57} & 60.21 & 60.37 & \textbf{62.03} & 59.19 & \textbf{61.79} \\
Image QA\,(5) & \textbf{68.82} & 61.22 & \textbf{70.18} & 66.98 & 68.90 & \textbf{71.04} \\
Image Loc.\,(4) & 70.46 & \textbf{76.52} & 78.24 & \textbf{83.78} & 71.98 & \textbf{74.51} \\
VisDoc\,(5) & \textbf{77.91} & 69.06 & \textbf{74.27} & 73.24 & 74.54 & \textbf{78.70} \\
\textit{Overall}\,(24) & \textbf{66.57} & 62.89 & \textbf{67.62} & 67.09 & 65.32 & \textbf{68.03} \\
\bottomrule
\end{tabular}
\endgroup
\end{table}

\paragraph{Merger-level adaptations.}
Pruning rules often depend on where features are extracted relative to the vision--language projector.
When transferring these methods, we find that changing how scores are computed or where scoring features are collected can simplify implementation and improve retrieval performance.

Earlier models such as LLaVA-1.5~\cite{liu2024llava15} connect the vision encoder to the LM through a token-wise projector that preserves the token count, a common interface for pruning methods.
Modern architectures such as Qwen3-VL instead use a merger that maps each $2\times2$ patch group to one LM-width token~\cite{bai2025qwen3vl}.
This module aligns the feature dimensions and reduces the sequence length processed by the LM.
It also changes the token grid on which a pruning rule operates.
We therefore test whether treating the merger as the projection interface and deriving scores directly from its output features provides an effective transfer strategy.
Feature norms and feature similarities offer readily available salience signals without attention-map extraction.

The M variants perform a single reduction after the merger and before LM layer 0, with the same selection or fusion applied to aligned DeepStack features.
N\"uwa-M uses token L2 norms to select spatial anchors and aggregates surrounding features at this boundary.
SCoRe-M replaces attention salience with a temperature-0.1 softmax over cosine similarity to the normalized mean of L2-normalized merger outputs.
It retains weighted farthest-point selection, with minimum cosine distance multiplied by normalized salience raised to 0.8.
MMTok-M evaluates both visual coverage and text relevance in the post-merger space.
Table~\ref{tab:supp:method-adaptations} compares these variants with the paper reproductions on all 24 tasks at four matched final token budgets; intermediate token counts follow each implementation.

MMTok-M improves Overall by 2.56--2.97 points at all four budgets.
SCoRe-M and N\"uwa-M gain 6.06--15.14 and 5.54--21.11 points on localization, respectively.
SCoRe-M also loses 4.76--7.90 points on QA and 8.02--10.06 on VisDoc, so its Overall gain is limited to 5\% retention.
N\"uwa-M improves Overall at the three lower retention rates but falls slightly behind at 15\%.

These results show that modifying and simplifying a pruning implementation can improve transfer at particular task and retention settings.
Replacing attention with feature-based proxies, such as N\"uwa-M's L2 norms at the merger output, provides a practical alternative to preserving the original scoring pipeline.
SCoRe and N\"uwa exhibit strong, consistent task dependence: their simplified proxies improve localization at every retention rate, while the original scores remain stronger on classification and document retrieval.
MMTok-M shows a broader advantage: computing both scores in the same post-merger space outperforms the original arrangement across pre- and post-merger features in all five task groups at all four retention rates.
The scoring space and extraction boundary are therefore central design choices when transferring pruning methods to new embedding architectures.

\section{Does Answer Evidence Survive Local Token Removal?}
\label{sec:supp:key-region}

\begin{figure*}[t]
  \centering
  \includegraphics[width=\textwidth]{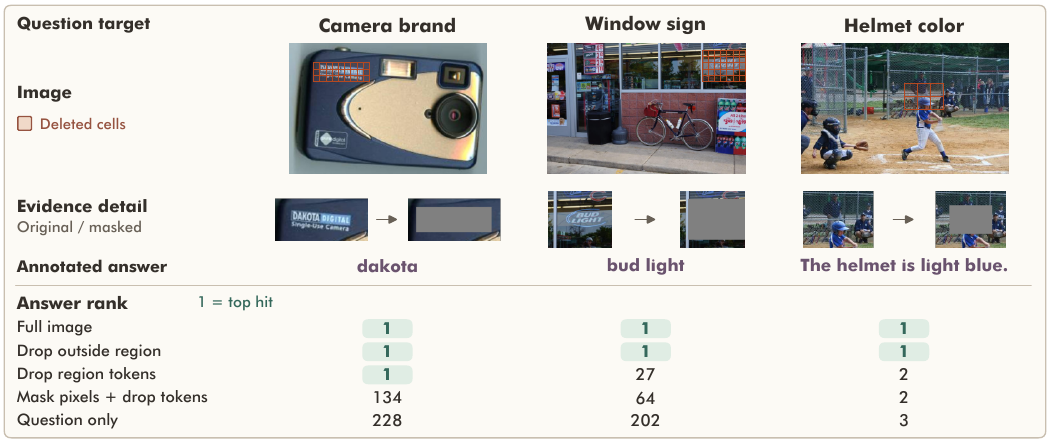}
  \caption{\textbf{Removing evidence before or after vision encoding.}
  Outlined cells mark the tokens removed at the merger output. Paired close-ups show the original region and the same cells filled with the channel mean.
  Each column tracks the annotated answer among 1,000 candidates. The five outside-region controls give the same rank for each example shown.}
  \label{fig:supp:key-region}
\end{figure*}

For a question about a camera brand, does the language model need the tokens at the brand label to retrieve the answer?
We inspected the first 24 queries from each of GQA~\cite{hudson2019gqa} and TextVQA~\cite{singh2019textvqa} in our evaluation export.
Before running the model, we selected 10 GQA and 12 TextVQA questions whose answer evidence we could mark with boxes, such as a helmet or a shop sign.
Qwen3-VL-Embedding-2B encodes each query at its native grid resolution with PIL bicubic preprocessing, BF16, and FlashAttention-2.
It ranks the original 1,000 candidate answers for each question by cosine similarity. A hit requires the annotated answer ID to rank first.

\paragraph{Controlling removal location.}
The \emph{Full image} condition establishes which queries the unmodified model retrieves correctly.
In \emph{Drop region tokens}, we delete every merged cell that overlaps a marked box after vision encoding and before the first LM layer.
These cells account for 19.1\% of visual tokens per image on average in GQA and 6.6\% in TextVQA.
We remove the same rows from all three DeepStack streams and preserve the original positions of the remaining tokens.
This condition tests whether the LM requires tokens at the evidence locations after the vision encoder has processed the full image.
\emph{Drop outside region} deletes the same number of cells outside the boxes, with five spatial controls per query.
We translate the mask where it fits and use a compact disjoint region otherwise.
The comparison separates the effect of removal location from the effect of reducing the token count.

\paragraph{Controlling evidence availability.}
A hit after local token removal can arise from evidence encoded elsewhere or from the question alone.
\emph{Mask pixels + drop tokens} distinguishes these possibilities by replacing pixels under the same cells with the channel mean before vision encoding, then deleting the same token rows.
The LM receives identical token positions and counts in the two deletion conditions; only the vision encoder's access to the marked pixels changes.
Their difference tests whether those pixels influence the retained visual features before the LM sees them.
\emph{Question only} removes the entire image and measures success from the question and candidate representations without visual input.
All five conditions use the same candidate answers and ranking rule.

\newlength{\keyRegionContentWidth}
\begin{table}[t]
  \centering
  \caption{\textbf{Top-1 hits on questions with localized evidence.}
  Column headings give the number of selected questions. The outside-region row gives the count in each of five repeats.}
  \label{tab:supp:key-region}
  \begingroup
  \footnotesize
  \setlength{\tabcolsep}{4pt}
  \setlength{\keyRegionContentWidth}{\dimexpr\columnwidth-6\tabcolsep\relax}
  \renewcommand{\arraystretch}{1.18}
  \begin{tabular}{@{}>{\raggedright\arraybackslash}p{.46\keyRegionContentWidth}
    *{2}{>{\centering\arraybackslash}p{.18\keyRegionContentWidth}}
    >{\centering\arraybackslash}p{.18\keyRegionContentWidth}@{}}
    \toprule
    \raisebox{4pt}{\textbf{Query input}} & \shortstack{\strut\textbf{GQA}\\\strut(10)} & \shortstack{\strut\textbf{TextVQA}\\\strut(12)} & \shortstack{\strut\textbf{Total}\\\strut(22)} \\
    \midrule
    Full image               & 9 & 11 & 20 \\
    Drop outside region      & 9 & 11 & 20 \\
    Drop region tokens       & 7 &  8 & 15 \\
    Mask pixels + drop tokens & 5 &  2 &  7 \\
    Question only            & 8 &  2 & 10 \\
    \bottomrule
  \end{tabular}
  \endgroup
\end{table}

\paragraph{Location matters beyond token count.}
All five outside-region controls preserve the full-image hit status of every query, whereas deleting the marked tokens preserves 15 of the 20 full-image hits (\cref{tab:supp:key-region}).
The loss of five hits therefore depends on which cells are removed, rather than token count alone.
The question-only control identifies a second source of successful retrieval:
eight of ten GQA queries are answered without visual input.
This control motivates examining queries missed without visual input.

\paragraph{Evidence can survive outside its original cells.}
Among the ten TextVQA queries missed by the question-only encoder, the full image yields nine hits.
Six remain correct after local token removal, but none remain correct when the same pixels are masked before encoding.
The camera-brand example in \cref{fig:supp:key-region} retains rank 1 after token removal and falls to rank 134 after masking and removal.
The question and retained token positions are unchanged, so this difference supports information transfer from the marked pixels into retained visual representations before LM processing.

The window-sign example shows the complementary case: token removal alone moves the correct answer from rank 1 to rank 27.
Together, these controls reveal both distributed and localized answer evidence.
Deleting a token after visual encoding does not necessarily remove the information from its original image region, but some fine-grained details still depend on their local tokens.
This distinction motivates compression that preserves contextual information while retaining informative local details.

\end{document}